%% file: main.tex
\pdfoutput=1
\documentclass{article}
\usepackage{iclr2027_conference,times}

\usepackage[utf8]{inputenc}
\usepackage[T1]{fontenc}
\usepackage{hyperref}
\usepackage{url}
\usepackage{booktabs}
\usepackage{amsfonts}
\usepackage{nicefrac}
\usepackage{microtype}
\usepackage{xcolor}
\usepackage{graphicx}
\usepackage{enumitem}
\usepackage{multirow}
\usepackage{subcaption}

\usepackage{amsmath, amssymb, amsthm}
\usepackage{mathtools}
\usepackage{wrapfig}

\newcommand{\up}[1]{\textcolor{blue}{+#1}}
\newcommand{\dn}[1]{\textcolor{red}{$-$#1}}
\newcommand{\upb}[1]{\textcolor{blue}{\textbf{+#1}}}
\newcommand{\dnb}[1]{\textcolor{red}{$-$#1}}

\hypersetup{pdftitle={ReCycle: Training Visuomotor Diffusion Policies on Unlabeled Data with Cycle-Consistency},
pdfauthor={Aniket Roy, Yichi Zhang, Van Thanh Le, Sriram Narayanan, Rajnish Gupta, Ziyu Jiang, Yu-Kai Huang, Zaid Tasneem, Manmohan Chandraker}}

\title{ReCycle: Training Visuomotor Diffusion \\ Policies on Unlabeled Data with \\ Cycle-Consistency}

\author{%
\begin{tabular}[t]{@{}l@{}}
\textbf{Aniket Roy$^{1}$, Yichi Zhang$^{2}$, Van Thanh Le$^{3}$, Sriram Narayanan$^{4}$, Rajnish Gupta$^{1}$,}\\
\textbf{Ziyu Jiang$^{1}$, Yu-Kai Huang$^{1}$, Zaid Tasneem$^{1}$, Manmohan Chandraker$^{1,5}$}\\[4pt]
\normalfont\small $^{1}$NEC Laboratories America \quad $^{2}$Stony Brook University \quad $^{3}$Northeastern University\\
\normalfont\small $^{4}$Carnegie Mellon University \quad $^{5}$University of California, San Diego
\end{tabular}}

\iclrfinalcopy
\begin{document}

\maketitle

\begin{abstract}
Visuomotor diffusion policies are trained by imitation on action-labeled demonstrations,
which are orders of magnitude scarcer than action-free video. Classical control couples
forward and inverse dynamics through a shared notion of action: the action that explains
a transition must also produce it. Many recent diffusion policies already represent this
structure: their policy, forward-dynamics, and inverse-dynamics roles are conditionals of
one learned distribution, linked by a shared latent action. Yet imitation constrains
these conditionals only on the demonstrations, so the denoised trajectory space is
optimized for imitation accuracy alone. We constrain it to also encode action-consistent
transition structure by enforcing that latent actions inferred from a transition are
sufficient for forward evolution under the same policy latent space. The resulting
cycle-consistency objective turns action-free video into supervision for the policy
without fabricating action labels. Enforced naively on out-of-domain video, however, it
degrades performance, for two reasons: unlabeled transitions may not be realizable by the
robot, and the cycle gradients conflict with the supervised signal. We address the first
with slot-wise latent mixup, which brings unlabeled transitions in-domain while leaving
the action variable untouched, and the second with a staged schedule and batch-relative
variance reweighting. The resulting recipe, ReCycle, plugs into Cosmos Policy (CP),
Unified Video Action Model (UVA), and Video Policy (VP) without changing inference.
Using action-free video from physics simulation, other robots, or humans, ReCycle
improves CP, UVA, and VP by up to $+5.4$, $+8.3$, and $+40.0$~pp on LIBERO-10 and
RoboCasa, and improves CP's real-robot success by $+18.3$~pp on average. Its gains also persist under shifted friction, contact softness, and damping. Gains are largest when the unlabeled transitions contain dynamics relevant to the target task and shrink or reverse when the transition statistics are mismatched.

\textbf{Project page:} \url{https://aniket004.github.io/ReCycle}
\end{abstract}

\input{Sec/intro}
\input{Sec/related}
\input{Sec/method}
\input{Sec/experiments}
\input{Sec/conclusion}

\bibliographystyle{iclr2027_conference}
\bibliography{main}

\appendix
\input{Sec/appendix}

\end{document}

%% file: Sec/intro.tex
\vspace{-0.2cm}
\section{Introduction}
\vspace{-0.2cm}
\label{sec:intro}
\begin{figure}
\centering
\includegraphics[width=\linewidth]{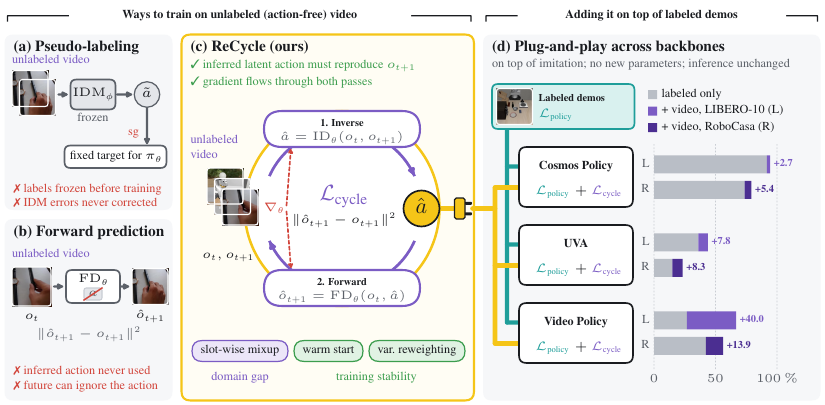}
\vspace{-0.2cm}
\caption{\textbf{Training policies on unlabeled video.}
\textbf{(a)}~Pseudo-labeling freezes IDM-inferred actions.
\textbf{(b)}~Forward prediction can ignore the action.
\textbf{(c)}~\textbf{ReCycle} requires an inferred latent action
$\hat{a}$ to reproduce the transition, training both passes end-to-end.
\textbf{(d)}~\textbf{Plug-and-play:} added on top of
$\mathcal{L}_{\text{policy}}$ with no new parameters or inference
changes, it improves Cosmos Policy, UVA, and Video Policy on
LIBERO-10 (L) and RoboCasa (R).}

\label{fig:teaser}
\vspace{-0.6cm}
\end{figure}
Visuomotor policies are typically trained by imitation on teleoperated
demonstrations~\citep{chi2023diffusion,nasiriany2024robocasa,liang2025video,kim2025cosmospolicy},
which are expensive to collect and orders of magnitude scarcer than action-free
video from simulation, other robots, and humans. We ask: \emph{how can action-free
video supervise a visuomotor policy without being converted into pseudo-action
labels?} Existing answers fall into three families. (i)~\emph{Visual
pretraining}~\citep{nair2022r3m,ma2023vip,xiao2022mvp,radosavovic2023realworld} shapes
what the policy sees but never supervises its actions. (ii)~\emph{Forward
prediction}~\citep{zhu2025uwm,li2025uva} learns to predict future frames, often with
the action masked (Fig.~\ref{fig:teaser}b), so it need not produce a meaningful
action variable. (iii)~\emph{Pseudo-action
labeling}~\citep{baker2022vpt,schmidt2024lapo,bruce2024genie} infers
actions or latent actions before policy training (Fig.~\ref{fig:teaser}a), committing
to them and inheriting their errors.

We propose a fourth one. Classical control couples forward and inverse dynamics
through a shared notion of action: the action that explains an observed transition
must also produce that transition under forward
simulation~\citep{featherstone2008rigid,khalil2002modeling}. We turn this coupling
into a training signal. From two frames of
action-free video, an inverse pass infers a latent action and a forward pass must
reconstruct the next frame from it (Fig.~\ref{fig:teaser}c). The inferred action must
therefore be \emph{sufficient to reconstruct the transition}: unlike forward
prediction, the forward model must use it, and unlike pseudo-labeling, it is never
frozen. Both passes are trained end-to-end in the representation the policy uses,
and the latent is grounded to executable robot actions by the demonstrations rather
than recovering the source embodiment's motor commands. Many diffusion policies
already support this: Cosmos Policy (CP) through conditioning masks over one
denoiser~\citep{kim2025cosmospolicy}, Unified Video Action Model (UVA) through decoupled heads over a joint
video--action latent~\citep{li2025uva}, and Video Policy (VP) through a video
model with an action decoder~\citep{liang2025video}. In each, the policy
$p_\theta(a\mid s)$, forward model $p_\theta(s'\mid s,a)$, and inverse model
$p_\theta(a\mid s,s')$ are conditionals of one distribution linked by a \emph{shared
latent action}. Yet imitation optimizes the denoised trajectory space for imitation
accuracy alone, so nothing makes these conditionals agree beyond the
demonstrations. \textbf{ReCycle} constrains this space to also encode
\emph{action-consistent transition structure} across policy generation, forward
roll-out, and inverse inference, by enforcing that latent actions inferred from a
transition are sufficient for forward evolution under the same policy latent space.
Because the constraint is defined on this shared interface rather than on a
particular network, it applies to any generative policy with compatible inverse and
forward paths.

Enforced naively on real corpora, the constraint \emph{degrades} performance, for two
reasons. Unlabeled video differs from robot data in viewpoint, embodiment, and scene
statistics~\citep{yang2025roboenvision,o2023open,stone2023open}, and some of its
transitions are not \emph{realizable} by any robot action. In addition, the imitation
and cycle losses \emph{conflict} on shared parameters early in training. We address
realizability with \emph{slot-wise latent mixup}, which blends only observation
latents and leaves the action variable untouched. We address gradient conflict with
a supervised warm start and \emph{batch-relative variance reweighting}. None of these
adds parameters.

Instantiated in CP, UVA, and VP without changing
inference, ReCycle improves each over its own labeled-only baseline, by up to
$+5.4$, $+8.3$, and $+40.0$~pp on LIBERO-10 and RoboCasa. It also improves CP's
real-robot success by $+18.3$~pp on average. It extracts supervision from
physics-diverse synthetic video (PhyCo, rendered with
Kubric~\citep{narayanan2026phyco}), cross-domain robot video, and human
video (SSv2~\citep{goyal2017something}). Its gains also persist under shifted friction, contact softness, and damping.
The benefit is not unconditional, however: arbitrary video is
not always useful. Action-free video improves the policy when its transition
distribution contains dynamics relevant to the target task, as in the contact-rich
coffee and sink tasks ($+26.7$ and $+20.0$~pp). It is neutral when demonstrations
already cover the task's dynamics, and it can hurt when the transition statistics
are mismatched, as with stove control. ReCycle provides a
mechanism for extracting policy supervision precisely where the unlabeled transition
structure overlaps with the target task.

In summary, our contributions are:
\begin{itemize}[leftmargin=*,itemsep=1pt,topsep=2pt]
\item We introduce ReCycle, a way to learn from action-free video: inferred actions must suffice
to reconstruct the transition, with both passes trained end-to-end in the policy's
shared transition space, which gives label-free supervision without fixed
pseudo-actions.
\item We identify transition realizability and policy--cycle gradient conflict as
the main reasons naive cycle training fails, and address them with slot-wise
latent mixup, a supervised warm start, and batch-relative variance reweighting.
\item ReCycle improves Cosmos Policy, UVA, and Video Policy on LIBERO-10 and
RoboCasa, and Cosmos Policy on a real robot, using physics-rich synthetic video,
cross-domain robot video, or in-the-wild human video. Gains persist under shifted friction, contact softness, and damping.
\item We show that the value of action-free video depends on transition overlap:
it helps when the video contains dynamics that the target task requires and the
demonstrations under-cover, and it can hurt when the transition statistics are
mismatched. ReCycle converts this overlap into policy supervision.
\end{itemize}

%% file: Sec/related.tex
\vspace{-0.4cm}
\section{Related Work}
\label{sec:related}
\vspace{-0.4cm}

\paragraph{Action-free video for robot policies.}
Prior work pretrains frozen visual encoders for lightweight policy
heads~\citep{nair2022r3m,ma2023vip,xiao2022mvp,radosavovic2023realworld,sermanet2018tcn},
often on large egocentric corpora~\citep{kim2025uniskill,zheng2026egoscale}, or learns
actions from video via pseudo-labeling~\citep{baker2022vpt} or unsupervised latent
actions~\citep{schmidt2024lapo,bruce2024genie,ye2025latent, pathak2017curiosity, agrawal2016learning}. These methods separate pretraining from
policy learning or commit to inferred actions. ReCycle instead trains the policy and
the self-supervised objective jointly, and keeps updating both inverse and forward
paths through shared parameters.
\vspace{-0.4cm}
\paragraph{Cycle-consistency and inverse--forward dynamics.}
Cycle-consistency supervises image translation~\citep{zhu2017cyclegan} and video
correspondence~\citep{dwibedi2019tcc,wang2019cvc}. In robotics, inverse--forward
consistency has been used for sim-to-real~\citep{christiano2016transfer}, learning
from observation~\citep{edwards2019imitating}, and embodiment-agnostic flow
representations~\citep{wang2025latent}. We apply it inside a diffusion policy whose
policy, forward, and inverse roles share parameters, so cycle gradients shape the
policy directly.
\vspace{-0.4cm}
\paragraph{Diffusion policies and unified video--action models.}
Diffusion policies~\citep{chi2023diffusion,ze20243d} are increasingly built on
video models, either by attaching action modules to pretrained video
generators~\citep{liang2025video,hu2024vpp,yang2025roboenvision,feng2025vidar,zhong2025flowvla}
or by training unified video--action models~\citep{li2025uva,zhu2025uwm}. VLAs~\citep{brohan2023rt2,kim2024openvla,black2024pi0,intelligence2025pi05,bu2025univla,li2025cogvla}
carry weaker temporal priors, and model-based
methods~\citep{sutton1991dyna,janner2019mbpo,hafner2023dreamerv3,hansen2023tdmpc2,zheng2025flare,jain2025sailor}
keep policy and world model separate. Cosmos Policy~\citep{kim2025cosmospolicy} unifies
policy, world model, and value in one video model. ReCycle adds a cycle objective on
action-free video to it, and to UVA and Video Policy alike.
\vspace{-0.4cm}

%% file: Sec/method.tex
\section{Method}
\label{sec:method}
\vspace{-0.2cm}
Section~\ref{sec:shared_latent} formalizes diffusion policies with forward and
inverse heads as coupled conditionals over a shared latent action.
Section~\ref{sec:method_cycle} derives the action-consistency constraint and its cycle
objective on action-free video. Section~\ref{sec:method_gap} explains the domain gap issue and mitigation.
\vspace{-0.2cm}
\subsection{Diffusion Policies as Coupled Conditionals over a Shared Latent Action}
\label{sec:shared_latent}
\vspace{-0.2cm}
Classical control couples forward (FD) and inverse dynamics (ID) through a shared notion of
action. For a deterministic system with forward dynamics $s'=\mathrm{FD}(s,a)$ and
any inverse $a=\mathrm{ID}(s,s')$ that selects an action explaining the transition,
\begin{equation}
\mathrm{FD}\big(s,\ \mathrm{ID}(s,s')\big) = s'
\quad\text{for every realizable transition } (s,s').
\label{eq:consistency_identity}
\end{equation}
The action is the variable through which the two maps agree.
Consider a diffusion policy that denoises a packed latent sequence
\begin{equation}
z = [\,s,\ a,\ s',\ V\,],
\label{eq:packed}
\end{equation}
where $s$ and $s'$ are current and future observation latents, $a$ is the action
latent, and $V$ an optional value. By choosing which slots are observed and which
are generated, the same denoiser $f_\theta$ realizes several conditionals of the
learned joint $p_\theta(s,a,s')$:
\begin{align}
\text{Policy:} &\quad a \sim p_\theta(a \mid s), &&\hat a = f_\theta([\,s,\cdot,\cdot,\cdot\,];\,m_{\mathrm{pol}}), \label{eq:pol}\\
\text{Forward dynamics:} &\quad s' \sim p_\theta(s' \mid s,a), &&\hat s' = f_\theta([\,s,a,\cdot,\cdot\,];\,m_{\mathrm{fd}}), \label{eq:fd}\\
\text{Inverse dynamics:} &\quad a \sim p_\theta(a \mid s,s'), &&\hat a = f_\theta([\,s,\cdot,s',\cdot\,];\,m_{\mathrm{id}}), \label{eq:id}
\end{align}
where $m$ is a conditioning mask and `$\cdot$' a slot to be generated. We write
$\mathrm{FD}_\theta(s,a)$ and $\mathrm{ID}_\theta(s,s')$ for the denoised
outputs of Eqs.~(\ref{eq:fd}) and~(\ref{eq:id}).
This masked-denoiser form follows Cosmos
Policy~\citep{kim2025cosmospolicy}, to which we add the inverse mask $m_{\mathrm{id}}$. How this structure is applied to UVA~\cite{li2025uva} and VP~\cite{liang2025video} is described in Appendix~\ref{sec:supple_plug_plag_recycle}.

The action slot is the literal variable linking the three roles: the forward
model consumes it to predict the future, the inverse model produces it to explain
a transition, and the policy produces it as its imitation target. Standard
training, however, supervises these roles only on labeled demonstrations
$\mathcal{D}_{\text{L}}=\{(s,a,s')\}$. Each conditional is then fit where demonstrations exist, and
nothing forces the three to agree with one another---or with
Eq.~\eqref{eq:consistency_identity}---on transitions the demonstrations do not
cover. The iteratively denoised trajectory space is therefore optimized for
imitation accuracy alone: it learns to reproduce expert action distributions but
is not constrained to encode how actions, observations, and transitions relate.

\begin{figure}
\centering
\includegraphics[width=1.0\linewidth]{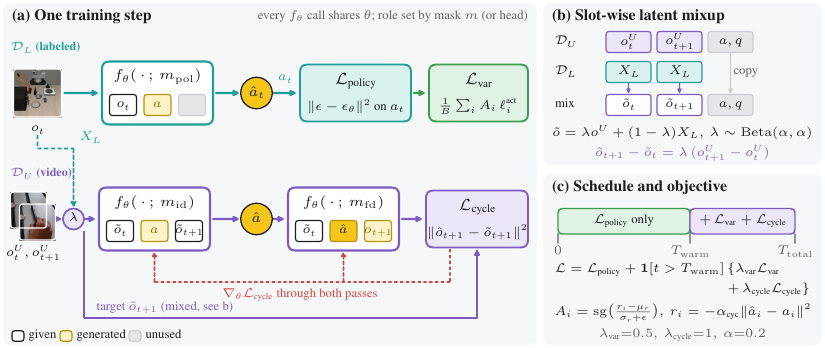}
\vspace{-0.4cm}
\caption{\textbf{Method.} (a) One training step. A single network $f_\theta$ plays
three roles, selected by mask or head: policy, inverse dynamics, and forward
dynamics. On labeled demonstrations it is trained with the imitation loss
$\mathcal{L}_{\mathrm{policy}}$, reweighted per sample by $\mathcal{L}_{\mathrm{var}}$.
On action-free video, pass 1 infers a latent action $\hat a$ and pass 2 must
reproduce the next frame from it. Gradients of $\mathcal{L}_{\mathrm{cycle}}$ flow
through both passes into the shared weights. (b) Slot-wise mixup (with $\alpha=0.2$) blends only
observation latents with a single labeled partner $X_L$, so the mixed pair remains
one real motion scaled by $\lambda$; action and proprioception slots are never
mixed. Frames in (a) show the blend in pixel space for illustration; mixing is
applied to VAE latents. (c) The cycle loss is enabled only after a supervised warm
start; without it, the inverse head collapses on out-of-domain video.}
\label{fig:method}
\vspace{-0.4cm}
\end{figure}
\vspace{-0.3cm}
\subsection{Cycle-Consistency on Unlabeled Video}
\label{sec:method_cycle}
\vspace{-0.2cm}
Our goal is to use abundant action-free video to supervise the policy, but a label mismatch stands in the way: standard policy learning requires action labels that unlabeled video cannot provide. The unified denoiser~\citep{kim2025cosmospolicy} resolves this mismatch architecturally--because the policy, world model, and inverse-dynamics heads share parameters, a constraint enforced through the latter two heads directly updates the policy backbone, with no action labels required. The iteratively denoised trajectory space of a diffusion policy is typically optimized only for imitation accuracy: it learns to reproduce expert action distributions but is not constrained to encode the dynamical relationships between actions, observations, and transitions. We constrain this space to also encode \textit{action-consistent transition} structure by enforcing that the latent action inferred from a transition is sufficient for forward evolution under the same policy latent space. This is the natural self-supervised objective in the shared latent space established above, and it requires no action labels. Let $\mathcal{D}_{\text{L}}$ denote the labeled robot dataset of trajectories with ground-truth actions and $\mathcal{D}_{\text{U}}$ denote the action-free video dataset without ground-truth labels.

Concretely, given a frame pair $(o_t, o_{t+1}) \sim
\mathcal{D}_{\text{U}}$, we run a two-pass cycle. The inverse-dynamics mask
$m_{\text{id}}$ first predicts a latent action that explains the
observed transition,
\begin{equation}
\hat{a}_t = f_\theta\big([\,o_t,\,\cdot,\,o_{t+1}\,];\,m_{\text{id}}\big),
\label{eq:idm_pass}
\end{equation}
where the action slot is masked and the model conditions only on the
two image latents. The forward-dynamics mask $m_{\text{fd}}$ then
reconstructs the future from the inferred action,
\begin{equation}
\hat{o}_{t+1} = f_\theta\big([\,o_t,\,\hat{a}_t\,];\,m_{\text{fd}}\big).
\label{eq:wm_pass}
\end{equation}
The cycle loss is the reconstruction error between the predicted and
observed next-frame latents,
\begin{equation}
\mathcal{L}_{\text{cycle}} = \mathbb{E}_{(o_t, o_{t+1}) \sim \mathcal{D}_{\text{U}}}\Big[\big\|\,\hat{o}_{t+1} - o_{t+1}\,\big\|_2^2\Big],
\label{eq:cycle_loss}
\end{equation}
and gradients flow through both passes, training the inverse-dynamics
and forward-dynamics heads jointly from video alone.

Unlike forward-only video prediction, this objective enforces two
properties. The inferred action $\hat{a}_t$ must be \emph{executable}:
passed through the forward model, it must recover the observed future.
The forward model must be \emph{action-faithful}: a future that ignores
$\hat{a}_t$ fails the reconstruction. The same action variable must
therefore explain a transition (inverse), produce it (forward), and stay
consistent with the imitation target (policy).

The latent $\hat{a}_t$ is not a robot command; grounding to the robot's
action space is left to $\mathcal{L}_{\text{policy}}$ on
$\mathcal{D}_{\text{L}}$. What $\mathcal{L}_{\text{cycle}}$ adds is a
forward model trained on far richer physical motion than the
demonstrations cover. It also yields a representation that explains
transitions through controllable latent actions rather than visual
correlations. The policy inherits both through the shared backbone.

\vspace{-0.3cm}
\subsection{Mitigating the Domain Gap with Unlabeled Data}
\label{sec:method_gap}
\vspace{-0.3cm}
The unlabeled corpus $\mathcal{D}_{\text{U}}$ differs from the
labeled robot dataset $\mathcal{D}_{\text{L}}$ in viewpoint, lighting,
embodiment, and scene statistics, which makes the cycle objective
non-trivial to deploy in practice. Naively activating
$\mathcal{L}_{\text{cycle}}$ alongside the supervised policy loss
$\mathcal{L}_{\text{policy}}$ from the first training iteration in
fact \emph{degrades} performance: cycle gradients from out-of-domain
video pull the shared representation away from the manifold on which
the policy must act before reliable action features have formed
(Tab.~\ref{tab:loss_ablation}). The two objectives compete for the same parameters, and no single loss weight resolves the trade-off. We address this with three mechanisms, each targeting a
distinct failure mode of the underlying policy/cycle trade-off:
\emph{temporal scheduling} of when the auxiliary objective is active,
\emph{distributional alignment} of its inputs, and \emph{gradient
stabilization} of the supervised signal in its presence.
\vspace{-0.3cm}
\paragraph{Curriculum scheduling.}
We separate the two objectives in time. In the first stage, the model
is trained only with $\mathcal{L}_{\text{policy}}$ on labeled
demonstrations for a fixed warmup of $T_{\text{warm}}$ iterations,
allowing the action head to form stable task-relevant representations.
In the second stage, analogous to a post-training or fine-tuning phase,
we activate $\mathcal{L}_{\text{cycle}}$ and $\mathcal{L}_{\text{var}}$ on $\mathcal{D}_{\text{U}}$
together with the slot-wise mixup described below. Empirically, this
staged curriculum is essential: without it, unlabeled video can hurt
performance substantially (Tab.~\ref{tab:loss_ablation}); with it, the
model is able to leverage the unlabeled data to improve generalization.
\vspace{-0.3cm}
\paragraph{Slot-wise latent mixup.}
We narrow the visual domain gap between $\mathcal{D}_{\text{U}}$
and $\mathcal{D}_{\text{L}}$ by mixing~\cite{zhang2018mixup,verma2019manifold} only image-style latents,
leaving the action variable that carries the structural claim of the
method untouched. For each training step, we sample a single mixing
coefficient $\lambda \sim \text{Beta}(\alpha, \alpha)$ and use it for
all image slots. For every image-style slot $k \in \mathcal{K}_{\text{img}}$,
we form a mixed latent
\begin{equation}
\tilde{x}^{(k)} = \lambda x^{(k)}_{\text{U}} + (1 - \lambda) x^{(k)}_{\text{L}},
\quad k \in \mathcal{K}_{\text{img}},
\label{eq:mixup}
\end{equation}
where $x^{(k)}_{\text{U}}$ comes from the unlabeled video batch and
$x^{(k)}_{\text{L}}$ is a detached latent from the labeled batch in
the same training step. We do not mix action, proprioceptive, or value
slots: these remain at their unlabeled values throughout the cycle
pass, so no ground-truth action information from $\mathcal{D}_{\text{L}}$
leaks into $\mathcal{L}_{\text{cycle}}$. When mixup is enabled, the
cycle reconstruction target in Eq.~\eqref{eq:cycle_loss} is the mixed
future latent $\tilde{o}_{t+1}$ rather than the original
$o^{\text{U}}_{t+1}$.

\vspace{-0.3cm}
\paragraph{Variance reweighting.}
The cycle objective can introduce noisy gradients during the
cycle-training stage, particularly when the unlabeled videos are
visually or physically distant from $\mathcal{D}_{\text{L}}$. To
stabilize the supervised signal in the presence of this noise, we
add a lightweight reweighting of the labeled action loss using the
model's own current action error as a reliability signal. For each
labeled sample $i$ in a mini-batch of size $B$, we compute the
action prediction error and a detached proxy reward
\vspace{-0.2cm}
\begin{equation}
e_i = \|\hat{a}_i - a_i\|_2^2,
\qquad
r_i = -\alpha_{\text{cyc}}\, e_i,
\end{equation}
\vspace{-0.2cm}
and form a batch-relative advantage
\vspace{-0.2cm}
\begin{equation}
A_i = \mathrm{sg}\!\left(\frac{r_i - \mu_r}{\sigma_r + \epsilon}\right),
\qquad
\mathcal{L}_{\text{var}} = \frac{1}{B} \sum_{i=1}^{B} A_i\, \ell^{\text{act}}_i,
\end{equation}
where $\mu_r$ and $\sigma_r$ are the batch mean and standard deviation
of $\{r_i\}_{i=1}^B$, $\ell^{\text{act}}_i$ is the per-sample action denoising loss and $\mathrm{sg}(\cdot)$ denotes stop-gradient.
Better-than-average samples receive positive advantage and reinforce
their action predictions; worse-than-average samples receive negative
advantage and are downweighted. This reweighting requires no added
forward passes and reduces the variance of the supervised gradient
without a learned critic.
\vspace{-0.3cm}
\paragraph{Full training objective.}
Combining the three terms gives the final loss,
\begin{equation}
\mathcal{L} = \underbrace{\mathcal{L}_{\text{policy}}}_{\text{supervised denoising}}
+ \mathbf{1}[\,t > T_{\mathrm{warm}}\,] \{ \lambda_{\text{var}}\, \underbrace{\mathcal{L}_{\text{var}}}_{\text{batch-relative reweighting}}
+ \lambda_{\text{cycle}}\, \ \underbrace{\mathcal{L}_{\text{cycle}}}_{\text{unlabeled cycle}} \}
\label{eq:total_loss}
\end{equation}
where $\mathcal{L}_{\text{policy}}$ and $\mathcal{L}_{\text{var}}$ operate
on $\mathcal{D}_{\text{L}}$ and $\mathcal{L}_{\text{cycle}}$ operates
on $\mathcal{D}_{\text{U}}$. All three terms share the same denoiser
$f_\theta$ and add no trainable parameters; the slot-wise mixup
modifies the inputs of $\mathcal{L}_{\text{cycle}}$ at training time
and likewise adds none.

%% file: Sec/experiments.tex
\vspace{-0.4cm}
\section{Experiments}
\label{sec:experiments}
\vspace{-0.2cm}
\subsection{Dataset and Benchmark}
\label{sec:dataset_benchmark}
\vspace{-0.3cm}
\begin{wraptable}{r}{0.50\textwidth}
\vspace{-0.9cm}
\centering
\caption{\small \textbf{Within-backbone gains from ReCycle.} Each block compares one
backbone with and without ReCycle under identical labeled data, training budget, and
evaluation episodes. Mean $\pm$ std over 3 seeds.}
\vspace{-0.25cm}
\label{tab:plugandplay}
\scalebox{0.55}{
\begin{tabular}{llcc}
\toprule
Method & Eval.\ scope (L / R) & LIBERO-10 & RoboCasa \\
\midrule
\multicolumn{4}{l}{\textcolor{gray}{\small Main benchmark evaluation}} \\
CP~\cite{kim2025cosmospolicy} & full: 10 / 24 tasks & $91.7 \pm 2.8$ & $73.75 \pm 3.1$ \\
CP + ReCycle & full: 10 / 24 tasks & $\mathbf{94.4 \pm 3.2}$ \textcolor{blue}{\scriptsize(+2.7)} & $\mathbf{79.17 \pm 2.4}$ \textcolor{blue}{\scriptsize(+5.4)} \\
\midrule
\multicolumn{4}{l}{\textcolor{gray}{\small Plug-in check on other architectures (task subsets)}} \\
UVA~\cite{li2025uva} & subset: 3 / 3 tasks & $36.1 \pm 4.5$ & $15.0 \pm 2.8$ \\
UVA + ReCycle & subset: 3 / 3 tasks & $\mathbf{43.9 \pm 4.8}$ \textcolor{blue}{\scriptsize(+7.8)} & $\mathbf{23.3 \pm 4.1}$ \textcolor{blue}{\scriptsize(+8.3)} \\
\cmidrule(lr){1-4}
VP~\cite{liang2025video} & subset: 3 / 3 tasks & $26.7 \pm 4.1$ & $42.2 \pm 2.4$ \\
VP + ReCycle & subset: 3 / 3 tasks & $\mathbf{66.7 \pm 6.7}$ \textcolor{blue}{\scriptsize(+40.0)} & $\mathbf{56.1 \pm 3.3}$ \textcolor{blue}{\scriptsize(+13.9)} \\
\bottomrule
\end{tabular}}
\vspace{-0.4cm}
\end{wraptable}

\textbf{Simulation benchmarks.}
We evaluate on \textbf{RoboCasa}~\citep{nasiriany2024robocasa} ($24$ Franka kitchen tasks, $50$ human demos each, $10$ trials per task across five scenes with unseen objects and held-out styles) and \textbf{LIBERO}~\citep{liu2024libero} (four Franka suites---Spatial, Object, Goal, Long---of $10$ tasks each with $50$ demos, following the CP~\citep{kim2025cosmospolicy} evaluation setup).

\textbf{Unlabeled video corpora.}
We use three sources of unlabeled video for $\mathcal{D}_{\text{U}}$: (i) PhyCo~\citep{narayanan2026phyco},
100K+ synthetic clips with varied friction, restitution, deformation, and applied force
under randomized appearance, viewpoint, and lighting (our default); (ii) LIBERO videos
with action labels removed, as cross-domain robot video; and (iii) Something-Something
v2 (SSv2)~\citep{goyal2017something}, $\sim$220K human hand--object clips across 174
interaction templates. Unless otherwise noted, we sample 2k clips from each source.

\begin{wraptable}{r}{0.5\textwidth}
\vspace{-0.6cm}
\centering
\small
\setlength{\tabcolsep}{3pt}
\caption{\small{Effect of unlabeled data source on success rate under friction and softness perturbations, on coffee tasks. We compare PhyCo (in-domain simulation), LIBERO (cross-domain robot video), and SSv2 (in-the-wild human video) against the Cosmos Policy baseline. On coffee, all three substantially improve over CP, with SSv2 yielding the largest gain (\textbf{+17.78}~pp avg.).}}
\vspace{-0.2cm}
\label{tab:unlabeled_data_combined}
\scalebox{0.6}{
\begin{tabular}{llcccc|ccc}
\toprule
& & \multicolumn{4}{c|}{\textbf{Unlabeled Data Source }} & \multicolumn{3}{c}{\textbf{$\Delta$ vs. CP (pp)}} \\
\cmidrule(lr){3-6} \cmidrule(lr){7-9}
\textbf{Pert.} & \textbf{Scale} & \textbf{None (CP)} & \textbf{PhyCo} & \textbf{LIBERO} & \textbf{SSv2} & \textbf{PhyCo} & \textbf{LIBERO} & \textbf{SSv2} \\
\midrule
\multicolumn{9}{l}{\textit{Coffee tasks (CoffeeSetupMug, CoffeeServeMug, CoffeePressButton)}} \\
\midrule
\multirow{3}{*}{Friction}
& 0.50 & 60.00 & 73.33 & 70.00 & \textbf{76.67} & \textcolor{blue}{$+13.33$} & \textcolor{blue}{$+10.00$} & \textcolor{blue}{$\mathbf{+16.67}$} \\
& 1.00 & 50.00 & 76.67 & 66.67 & \textbf{83.33} & \textcolor{blue}{$+26.67$} & \textcolor{blue}{$+16.67$} & \textcolor{blue}{$\mathbf{+33.33}$} \\
& 2.00 & 56.67 & 63.33 & \textbf{70.00} & \textbf{70.00} & \textcolor{blue}{$+6.67$} & \textcolor{blue}{$+13.33$} & \textcolor{blue}{$+13.33$} \\
\cmidrule(l){2-9}
\multirow{3}{*}{Softness}
& 2 & 60.00 & \textbf{73.33} & 70.00 & \textbf{73.33} & \textcolor{blue}{$+13.33$} & \textcolor{blue}{$+10.00$} & \textcolor{blue}{$+13.33$} \\
& 4 & 56.67 & 66.67 & 70.00 & \textbf{73.33} & \textcolor{blue}{$+10.00$} & \textcolor{blue}{$+13.33$} & \textcolor{blue}{$\mathbf{+16.67}$} \\
& 8 & 60.00 & 63.33 & \textbf{76.67} & 73.33 & \textcolor{blue}{$+3.33$} & \textcolor{blue}{$\mathbf{+16.67}$} & \textcolor{blue}{$+13.33$} \\
\cmidrule(l){2-9}
\multicolumn{2}{l}{\textit{Avg.}} & 57.22 & 69.44 & 70.56 & \textbf{75.00} & \textcolor{blue}{$+12.22$} & \textcolor{blue}{$+13.33$} & \textcolor{blue}{$\mathbf{+17.78}$} \\
\bottomrule
\end{tabular}}
\vspace{-0.4cm}
\end{wraptable}
\vspace{-0.3cm}
\subsection{Plug-and-play across methods}
\vspace{-0.2cm}
Because ReCycle needs only an inverse and a forward path, the same objective plugs
into CP, UVA, and VP without changing inference. We measure \emph{within-backbone}
gains: each backbone is compared only with itself, with and without ReCycle, under
identical labeled data, budget, and evaluation, to show transfer across architectures
rather than to rank them. CP, our main evaluation, uses the full suites (LIBERO-10:
10 tasks; RoboCasa: 24 tasks $\times$ 10 episodes, trained on 40k iter + 5k iter with 2k PhyCo data). UVA and VP use 3-task subsets of LIBERO-10 (stove + moka pot, both moka pots, cream cheese + butter) and RoboCasa
(OpenDrawer, PnPCounterToCab, TurnOnSinkFaucet), with 3 seeds $\times$ 20 episodes
per task from identical initial states. UVA and VP use the same 2k-clip SSv2 subset. Each
baseline is trained for 10k iterations on labeled data, then for 5k more with
$\mathcal{L}_{\text{var}}$ and $\mathcal{L}_{\text{cycle}}$ enabled
(Eq.~\ref{eq:total_loss}).

ReCycle improves every backbone on both benchmarks (Tab.~\ref{tab:plugandplay}), most
where supervised training leaves the most headroom. VP gains $+40.0$~pp on LIBERO-10
and $+13.9$~pp on RoboCasa, while a matched control trained for the same 5k iterations
without the cycle term degrades to $\approx 20\%$ on RoboCasa, so the gain is not due
to extra training. The warm start is essential: without it, UVA's inverse head
collapses to a near-constant action on SSv2 ($-13.9$~pp).

\vspace{-0.3cm}
\subsection{Effect of Unlabeled Data Source}
\label{sec:source_ablation}
\vspace{-0.3cm}

We test our cycle-consistency framework with three sources of unlabeled video--physics-rich simulation (PhyCo, controlled friction/restitution/deformation), cross-domain robot video (LIBERO with action labels stripped), and in-the-wild human video (SSv2) w.r.t. RoboCasa tasks (coffee)--to disentangle whether \emph{unlabeled video} helps in general or whether \emph{physics-rich video} specifically helps, holding all other settings fixed. Table~\ref{tab:unlabeled_data_combined} reports results under friction and softness perturbations. On coffee tasks, all three sources improve over the Cosmos Policy baseline by $+12.2$, $+13.3$, and $+17.8$~pp respectively: gains do not require domain-matched simulation, and SSv2 surprisingly outperforms PhyCo, suggesting motion diversity in human video can compensate for the absence of explicit physical-parameter randomization.

\begin{table}[t]
\begin{minipage}{0.4\textwidth}
\centering
\caption{\small{Task-category success rates comparing CP with ReCycle trained on $2$k PhyCo videos, weighted by category size. Our method improves overall, with strong gains on Coffee and Sink, but regresses on Stove and Drawer--motivating further study with larger unlabeled corpora.}}
\label{tab:robocasa_taskwise}
\scalebox{0.6}{
\begin{tabular}{lcccc}
\toprule
Category & $n$ & CP & ReCycle & $\Delta$ (pp) \\
\midrule
Pick \& Place & 8 & 60.00 & 63.75 & \textcolor{blue}{$+3.75$} \\
Door & 4 & 97.50 & 97.50 & $0.00$ \\
Drawer & 2 & 95.00 & 90.00 & \textcolor{red}{$-5.00$} \\
Stove & 2 & 70.00 & 55.00 & \textcolor{red}{$-15.00$} \\
Sink & 3 & 76.67 & 96.67 & \textcolor{blue}{$+20.00$} \\
Coffee & 3 & 50.00 & 76.67 & \textcolor{blue}{$+26.67$} \\
Microwave & 2 & 95.00 & 95.00 & $0.00$ \\
\midrule
\textbf{Overall} & \textbf{24} & \textbf{73.75} & \textbf{79.17} & \textcolor{blue}{$\mathbf{+5.42}$} \\
\bottomrule
\end{tabular}}
\end{minipage}
\hfill
\begin{minipage}{0.55\textwidth}
\centering
\caption{\small{Per-task success rates on RoboCasa under varying amounts of unlabeled PhyCo data, each configuration trained for $1$k iterations. Adding data generally improves performance, with Coffee saturating beyond $10$k videos and Stove improving monotonically through $50$k.}}
\label{tab:scaling_per_task}
\scalebox{0.7}{
\begin{tabular}{llccc}
\toprule
Category & Task & 5k & 10k & 50k \\
\midrule
\multirow{3}{*}{Coffee}
& CoffeeSetupMug & 40 & 50 & 60 \\
& CoffeeServeMug & 70 & 80 & 70 \\
& CoffeePressButton & 90 & 90 & 90 \\
\cmidrule(lr){2-5}
& \textbf{Average} & \textbf{66.7} & \textbf{73.3} & \textbf{73.3} \\
\midrule
\multirow{2}{*}{Stove}
& TurnOnStove & 50 & 55 & 65 \\
& TurnOffStove & 20 & 25 & 25 \\
\cmidrule(lr){2-5}
& \textbf{Average} & \textbf{35.0} & \textbf{40.0} & \textbf{45.0} \\
\bottomrule
\end{tabular}}
\end{minipage}
\vspace{-0.4cm}
\end{table}
\vspace{-0.3cm}

\begin{wrapfigure}{r}{0.6\textwidth}
\vspace{-0.5cm}
\centering
\includegraphics[scale=0.22]{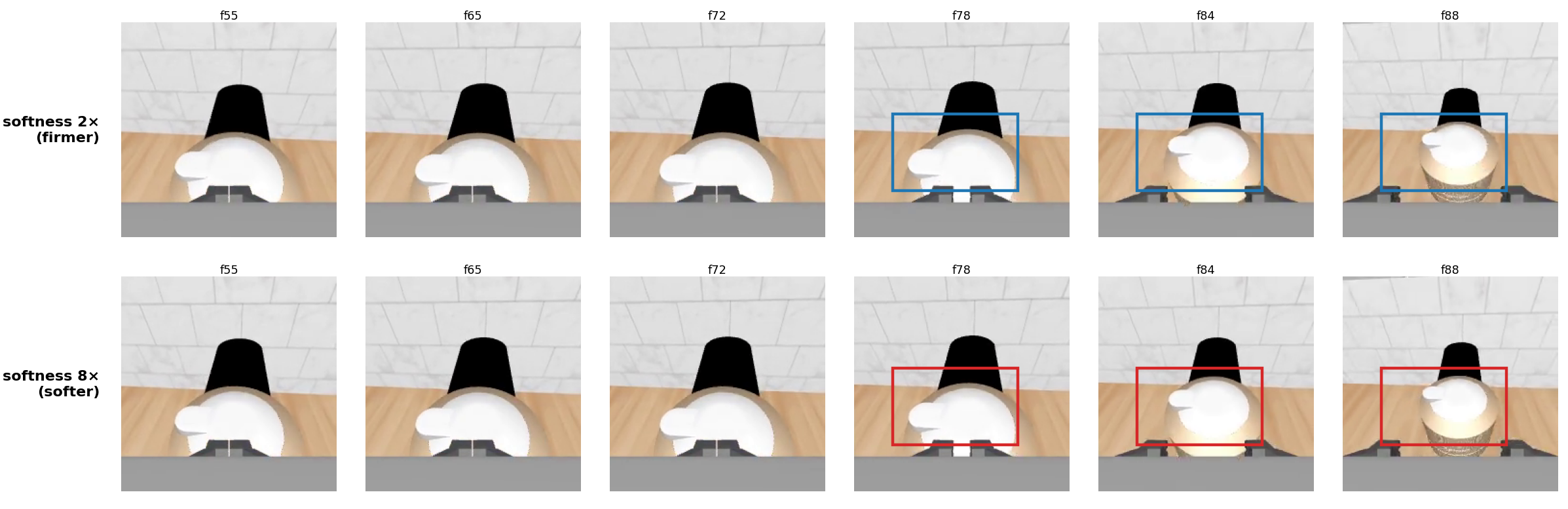}
\caption{\small{Compliant-button physics. Softness $2\times$ (top, firm) vs.\ $8\times$ (bottom, soft) on \texttt{CoffeePressButton} ep.\ 0. Around $f_{72}$$\to$$f_{88}$ the gripper contacts the button (boxed): at $8\times$ it indents the button deeper into the dome and keeps descending after the $2\times$ run has bottomed out. Both episodes complete the press.}}
\label{fig:button_softness}
\vspace{-0.4cm}
\end{wrapfigure}

\subsection{Task dependency of unlabeled data and cycle loss}
\vspace{-0.3cm}
Action-free video is not uniformly useful: it helps when its transitions contain
dynamics relevant to the target policy and can hurt when their statistics are
mismatched (Tab.~\ref{tab:robocasa_taskwise}, 2k PhyCo videos). The largest gains are
on Coffee ($+26.67$~pp) and Sink ($+20.00$~pp), which depend on sustained contact
under variable physics. PhyCo spans exactly these dynamics, and demonstrations cover
them only thinly. Door and Microwave ($0$~pp) involve stereotyped articulated motion
that demonstrations already cover, so the cycle signal neither helps nor hurts. Stove
($-15.00$~pp) and Drawer ($-5.00$~pp) are mismatched: stove control hinges on small
knob rotations and fine visual cues absent from PhyCo, and drawer opening is a
constrained rigid-body motion outside its coverage. \textbf{The benefit of action-free
video is thus governed by the overlap between its transitions and the target task's
dynamics, not by the volume of video.} Where the two overlap, ReCycle transfers that
structure to the policy by requiring latent actions to reproduce the unlabeled
transitions.
\vspace{-0.3cm}
\paragraph{Scaling unlabeled physical data.}
CP underperforms on coffee tasks such as \texttt{CoffeeSetupMug} and \texttt{PressButton} (Tab.~\ref{tab:robocasa_taskwise}), which we hypothesize demand greater physical awareness--e.g., \texttt{PressButton} (Fig.~\ref{fig:button_softness}) requires reasoning about contact compliance to apply appropriate force. Tab.~\ref{tab:scaling_per_task} shows adding PhyCo data improves performance with diminishing returns beyond $10$k videos: success rate saturates between $10$k and $50$k, indicating moderate amounts of physically grounded data suffice. Stove tasks show the opposite pattern, improving monotonically through $50$k--some task families benefit from substantially larger unlabeled corpora. All variants use batch size $20$, $1$k iterations, and $10$ episodes per task.
\vspace{-0.3cm}

\paragraph{Contact physics determines success.}
To isolate the effect of physical properties, we run a controlled comparison on the same policy and scene (Fig.~\ref{fig:hotdog_friction}, \texttt{PnPCabToCounter}, ep.\ 7), varying only the global tangential-friction coefficient $\mu$ in MuJoCo. Under low friction ($\mu=0.25$), the hot dog is grasped but slips by $f_{184}$; the policy continues executing its planned motion with an empty gripper and times out at $500$ frames. Under high friction ($\mu=2.0$), the same policy succeeds in $162$ frames. The failure is not caused by an incorrect trajectory but by a change in contact dynamics--motivating incorporating physical awareness into the policy itself.
\vspace{-0.3cm}
\subsection{How to Incorporate Unlabeled Video}
\label{sec:incorporation_ablation}
\vspace{-0.3cm}
\begin{wraptable}{r}{0.5\textwidth}
\vspace{-0.2cm}
\centering
\caption{\small{Per-task success rates (\%) on coffee-related RoboCasa tasks,
comparing the CP baseline against alternative ways
of using the PhyCo unlabeled corpus.}}
\vspace{-0.2cm}
\label{tab:coffee_baselines}
\scalebox{0.6}{
\begin{tabular}{lcccc}
\toprule
Task & CP & Pseudo-label & Forward-only & ReCycle (ours) \\
\midrule
CoffeeSetupMug & 30 & 40 & 50 & \textbf{60} \\
CoffeeServeMug & 50 & 80 & 70 & \textbf{80} \\
CoffeePressButton & 70 & 90 & 90 & \textbf{90} \\
\midrule
\textbf{Mean} & 50.0 & 70 & 70 & \textbf{76.7} \\
\bottomrule
\end{tabular}}
\vspace{-0.4cm}
\end{wraptable}
Unlabeled video helps on the right tasks, but how that signal is consumed matters. We compare our cycle objective with two natural alternatives, all using the same backbone, labeled corpus, PhyCo subset, and training schedule. (1) \textbf{Action pseudo-labeling} trains an inverse-dynamics model on $\mathcal{D}_{\mathrm{L}}$, predicts pseudo-actions for PhyCo videos, and trains the policy on the union with the supervised diffusion loss; unlike our cycle objective, it freezes the pseudo-actions before policy training and inherits any biases of the IDM. (2) \textbf{Forward-only video prediction} trains next-frame prediction with the action slot masked, $\big\| f_\theta([o_t,\cdot];m_{\mathrm{fd}}) - o_{t+1} \big\|_2^2$, which can improve visual representations but does not require inferred actions to be executable. On coffee tasks (Tab.~\ref{tab:coffee_baselines}), our cycle objective achieves $76.7$\%, outperforming both alternatives (each $70.0$\%) and the baseline ($50.0$\%): the gain over pseudo-labeling shows end-to-end gradient flow through the IDM and world model beats freezing inferred actions, and the gain over forward-only prediction shows the round-trip executability constraint provides action grounding beyond visual representation learning.

\vspace{-0.2cm}
\subsection{Standard Benchmark Evaluation with and w/o physical perturbation}
\label{sec:main_results}
\begin{figure}[t]
\centering
\begin{minipage}{0.48\textwidth}
\centering
\includegraphics[width=\linewidth]{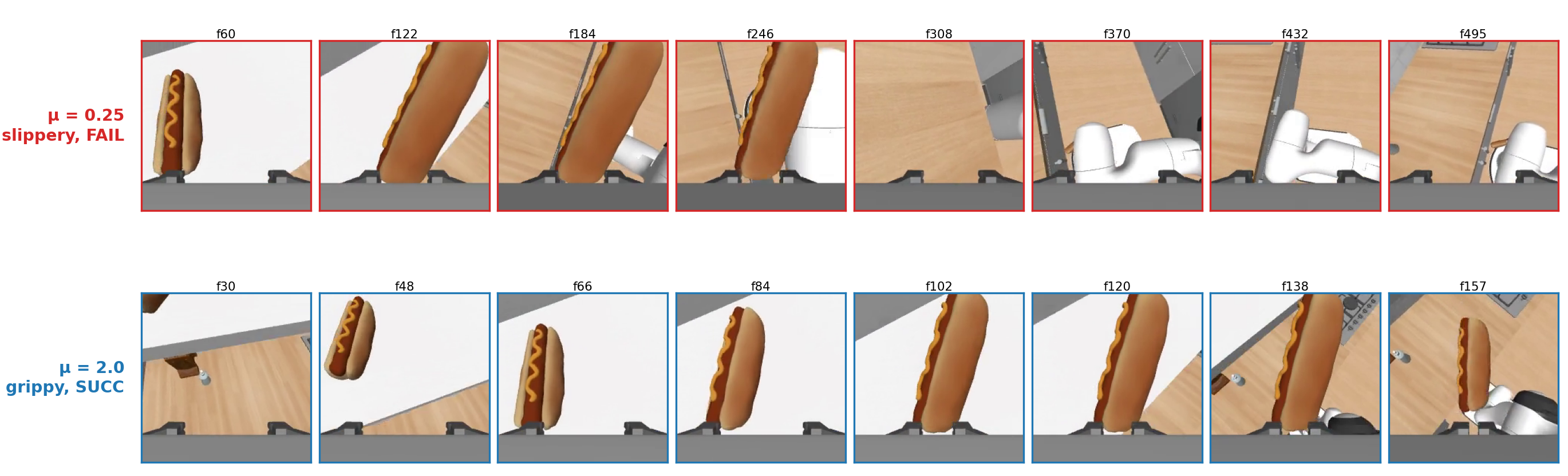}
\vspace{-0.5cm}
\caption{\small{Object dragging at low friction (\texttt{PnPCabToCounter} ep.\ 7). Wrist frames from the same policy, differing only in $\mu$. Top ($\mu=0.25$, slippery): hot dog slips by $f_{184}$, policy times out at $500$ frames (\textcolor{red}{FAIL}). Bottom ($\mu=2.0$, grippy): places at $f_{157}$ in $162$ frames (\textcolor{blue}{SUCCESS}).}}
\label{fig:hotdog_friction}
\end{minipage}
\hfill
\begin{minipage}{0.48\textwidth}
\centering
\includegraphics[width=\linewidth]{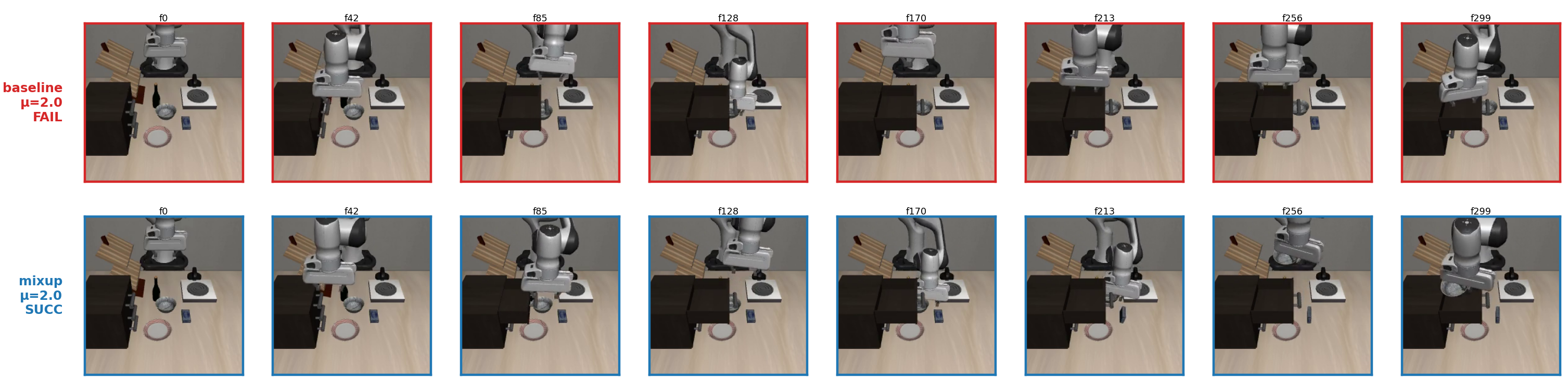}
\vspace{-0.5cm}
\caption{\small{LIBERO-Goal: open drawer \& place bowl ($\mu=2.0$, soft $=1.0$). At high friction the bowl sticks to the gripper/drawer lip during insertion: baseline loses contact alignment and times out (\textcolor{red}{FAIL}); ReCycle releases cleanly into the drawer (\textcolor{blue}{SUCCESS}).}}
\label{fig:libero_1}
\end{minipage}
\vspace{-0.3cm}
\end{figure}

\vspace{-0.2cm}
Although ReCycle is not trained for robustness, its gains carry over to
MuJoCo perturbations in friction, softness, damping, and controller gain
(Tab.~\ref{tab:perturbation_combined}). On RoboCasa, ReCycle improves over
CP on average in every perturbation family: $+2.78$~pp (friction),
$+2.64$~pp (softness), $+4.45$~pp (damping), and $+1.95$~pp (gain). On
LIBERO, where nominal success is near saturation, gains appear mainly
under perturbation, e.g., $+3.00$~pp at friction $2.0$ and $+6.50$~pp at
gain $1.5\times$. We attribute this by-product to the cycle objective
shaping the policy's dynamics representation rather than only its visual
features (Sec.~\ref{sec:method_cycle}). Consistent with this, ReCycle's
latent action linearly encodes physics parameters (friction, restitution)
better than Cosmos Policy ($+6.5$~pp avg.; App.~\ref{sec:inter}).
Qualitative rollouts (Figs.~\ref{fig:libero_1} and~\ref{fig:button_softness})
show ReCycle recovering from contact failures that defeat the baseline.

\begin{table}[t]
\centering
\caption{\small{Robustness to physical-parameter perturbations on RoboCasa
and LIBERO. We evaluate the CP baseline and our
method (+ReCycle) under varied friction, softness, damping,
and controller-gain coefficients. Adding unlabeled videos to
the baseline improves robustness across most settings, with
the largest gains concentrated at extreme parameter values
and on RoboCasa. Best per row within each benchmark in
\textbf{bold}.}}
\label{tab:perturbation_combined}
\scalebox{0.8}{
\begin{tabular}{ll ccc|ccc}
\toprule
& & \multicolumn{3}{c|}{RoboCasa} & \multicolumn{3}{c}{LIBERO} \\
\cmidrule(lr){3-5}\cmidrule(lr){6-8}
Perturbation & Coeff. & CP (\%) & +ReCycle (\%) & $\Delta$ (pp) & CP (\%) & +ReCycle (\%) & $\Delta$ (pp) \\
\midrule
\multirow{3}{*}{Friction}
& 0.25 & 75.00 & \textbf{77.08} & \up{2.08} & 97.00 & \textbf{98.00} & \up{1.00} \\
& 0.50 & 75.83 & \textbf{78.33} & \up{2.50} & 97.20 & \textbf{98.20} & \up{1.00} \\
& 2.00 & 73.75 & \textbf{77.50} & \up{3.75} & 91.75 & \textbf{94.75} & \up{3.00} \\
\cmidrule{2-8}
& \textit{Avg.} & 74.86 & \textbf{77.64} & \upb{2.78} & 95.32 & \textbf{96.98} & \upb{1.67} \\
\midrule
\multirow{3}{*}{Softness}
& 2.0 & 74.58 & \textbf{77.50} & \up{2.92} & \textbf{97.00} & 96.25 & \dn{0.75} \\
& 4.0 & 73.33 & \textbf{78.75} & \up{5.42} & 95.75 & \textbf{97.75} & \up{2.00} \\
& 8.0 & \textbf{76.67} & 76.25 & \dn{0.42} & 96.80 & \textbf{97.50} & \up{0.70} \\
\cmidrule{2-8}
& \textit{Avg.} & 74.86 & \textbf{77.50} & \upb{2.64} & 96.51 & \textbf{97.16} & \upb{0.65} \\
\midrule
\multirow{3}{*}{Damping}
& 0.25$\times$ & 77.08 & \textbf{80.42} & \up{3.34} & \textbf{96.35} & 95.75 & \dn{0.60} \\
& 1.0$\times$ & 73.75 & \textbf{79.17} & \up{5.42} & 97.55 & \textbf{98.25} & \up{0.70} \\
& 4.0$\times$ & 67.92 & \textbf{72.50} & \up{4.58} & \textbf{54.25} & 54.00 & \dn{0.25} \\
\cmidrule{2-8}
& \textit{Avg.} & 72.92 & \textbf{77.36} & \upb{4.45} & \textbf{82.72} & 82.67 & \dnb{0.05} \\
\midrule
\multirow{3}{*}{Gain}
& 0.5$\times$ & 0.83 & \textbf{1.25} & \up{0.42} & 2.25 & \textbf{2.50} & \up{0.25} \\
& 1.0$\times$ & 73.75 & \textbf{79.17} & \up{5.42} & \textbf{98.50} & 98.25 & \dn{0.25} \\
& 1.5$\times$ & 13.75 & 13.75 & 0.00 & 42.75 & \textbf{49.25} & \up{6.50} \\
\cmidrule{2-8}
& \textit{Avg.} & 29.44 & \textbf{31.39} & \upb{1.95} & 47.83 & \textbf{50.00} & \upb{2.17} \\
\bottomrule
\end{tabular}}
\end{table}

\subsection{Real-robot experiment}
\vspace{-0.2cm}
We use a Stretch 3 robot. We collected data for three tasks: (1) pick up apple and move it to black bowl, (2) pick cube and move it to the black patch on table, (3) pick up food and place it into wooden basket, with about 100 demonstrations per task. CP baseline and ReCycle are trained for $10k$ steps under matched action space and observations. For ReCycle, we use action stripped videos as unlabeled data. We observe that the task success rate (averaged over 20 trials per task) improves for ReCycle as shown in Tab.~\ref{tab:real_robot_sr}. Some success rollouts are shown in Fig.~\ref{fig:real_robot_task}. More details and rollouts are provided in Appendix~\ref{app:real-env}, and rollout videos are on the \href{https://aniket004.github.io/ReCycle}{project page}.
\vspace{-0.2cm}

\begin{figure}[t]
\centering
\includegraphics[width=\linewidth]{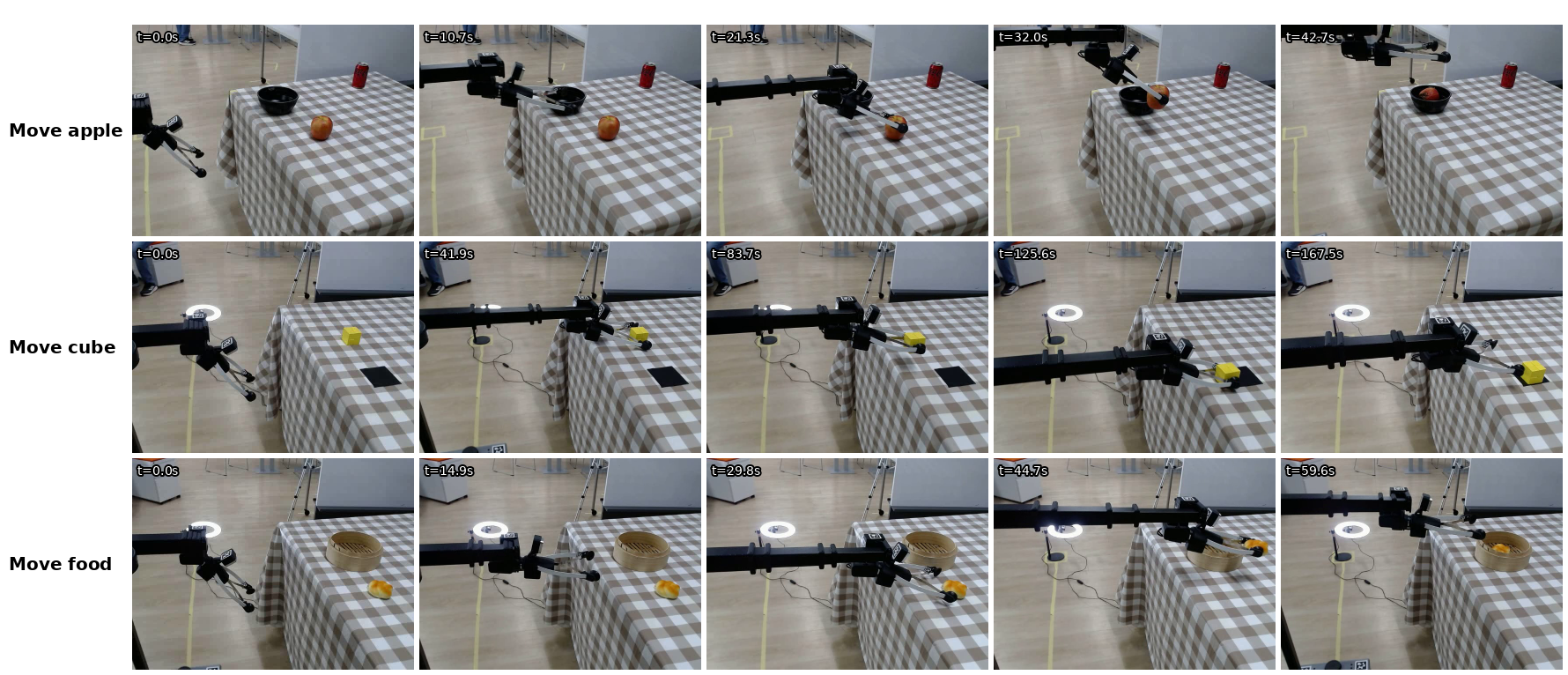}
\vspace{-0.3cm}
\caption{\small{Real-robot Stretch 3 evaluation. Top: Move apple to the black bowl, Middle: Move cube to the black patch, Bottom: Move food to the wooden basket.}}
\label{fig:real_robot_task}
\vspace{-0.3cm}
\end{figure}

\begin{table}[t]
\begin{minipage}[t]{0.42\textwidth}
\centering
\caption{\small Real-world comparison: success rate (\%), 20 trials per task.}
\label{tab:real_robot_sr}
\scalebox{0.8}{\begin{tabular}{@{}lccc@{}}
\toprule
\textbf{Method} & \textbf{Pick apple} & \textbf{Pick Cube} & \textbf{Pick food} \\
\midrule
CP & 60 & 50 & 55 \\
ReCycle & 80 & 65 & 75 \\
\bottomrule
\end{tabular}}
\end{minipage}\hfill
\begin{minipage}[t]{0.54\textwidth}
\centering
\caption{\small Loss-component ablation on RoboCasa.}
\label{tab:loss_ablation}
\scalebox{0.8}{\begin{tabular}{@{}cccccc@{}}
\toprule
$\mathcal{L}_{\text{policy}}$ & $\mathcal{L}_{\text{cycle}}$ & Curriculum & Mixup & $\mathcal{L}_{\text{var}}$ & Success rate (\%) \\
\midrule
\checkmark & & & & & 73.75 \\
\checkmark & \checkmark & & & & 40.30 \\
\checkmark & \checkmark & \checkmark & & & 62.18 \\
\checkmark & \checkmark & \checkmark & \checkmark & & 78.50 \\
\checkmark & \checkmark & \checkmark & \checkmark & \checkmark & \textbf{79.17} \\
\bottomrule
\end{tabular}}
\end{minipage}
\end{table}

\vspace{-0.2cm}
\paragraph{Limitations.}
ReCycle requires a backbone that exposes both an inverse and a forward
path, and it relies on a supervised warm start before the cycle term is
enabled. Its benefit depends on transition overlap with the
target task, and mismatched video can hurt (e.g., stove), so selecting
video by relevance is left to future work.

%% file: Sec/conclusion.tex
\vspace{-0.4cm}
\section{Conclusion}
\vspace{-0.4cm}
We presented ReCycle, a novel way to supervise visuomotor diffusion policies with
action-free video, as an alternative to visual pretraining, forward prediction, and
pseudo-labeling. Diffusion policies with forward and inverse dynamics already share a
latent action across their policy, forward, and inverse roles, which makes cycle
consistency a natural self-supervised objective: a latent action inferred from a
transition must be sufficient to reconstruct it, and both passes are trained
end-to-end in the policy's own representation. We showed that this objective works
only once two problems are resolved: early gradient conflict, resolved by a supervised
warm start, and cross-domain transition mismatch, resolved by slot-wise latent mixup.
Batch-relative reweighting adds further stabilization. Because ReCycle only requires
an inverse and a forward path, it plugs into Cosmos Policy, UVA, and Video Policy
without changing inference. It improves each over its labeled-only baseline, with gains that persist under shifted friction, contact softness, and damping, which indicates that it shapes the dynamics representation rather than only visual features. Finally, the value of action-free video depends on transition overlap: it helps when the video
contains dynamics relevant to the target task and can hurt when they are mismatched.
ReCycle turns this overlap into policy supervision, reducing dependence on
action-labeled demonstrations.

%% file: Sec/appendix.tex
\section{Appendix}

In this appendix, we provide the following details.
\begin{itemize}
\item More related works
\item Training details.
\item Real robot training details.
\item Analysis.
\item Quantitative and qualitative results.
\end{itemize}

\subsection{More Related Work}
\paragraph{Action-free video pretraining for robot policies.}
A long line of work has sought to leverage abundant action-free video for
downstream robot learning. Visual-representation pretraining methods such as
R3M~\citep{nair2022r3m}, VIP~\citep{ma2023vip}, MVP~\citep{xiao2022mvp,
radosavovic2023realworld}, and Time-Contrastive
Networks~\citep{sermanet2018tcn} train frozen encoders from human videos and
attach lightweight policy heads. A second line learns latent action spaces:
VPT~\citep{baker2022vpt} pseudo-labels videos using an inverse-dynamics
model, while LAPO~\citep{schmidt2024lapo} and GENIE~\citep{bruce2024genie}
learn latent actions in fully unsupervised fashion. More recent efforts
including UniSkill~\citep{kim2025uniskill} and
EgoScale~\citep{zheng2026egoscale} pretrain on egocentric human videos at
scale. We differ from these threads in two ways: prior approaches separate
pretraining from policy learning into distinct stages with frozen encoders
or auxiliary modules, while we jointly train the policy and self-supervised
objective end-to-end through a unified diffusion backbone; and
pseudo-labeling pipelines commit to inferred actions at IDM-training time
and inherit any biases of the predictor, whereas our cycle objective
continues to update both the IDM and world-model heads through gradient
flow on shared parameters.

\paragraph{Cycle consistency and inverse–forward dynamics.}
Cycle consistency has been widely used as a self-supervised signal in
image translation~\citep{zhu2017cyclegan}, video correspondence
learning~\citep{dwibedi2019tcc, wang2019cvc}, and motion estimation. Several
works in robotics apply related ideas: Christiano et
al.~\citep{christiano2016transfer} use inverse–forward consistency for
sim-to-real transfer, Edwards et al.~\citep{edwards2019imitating} learn
latent policies from observation by enforcing dynamics consistency, and
Latent Policy Steering~\citep{wang2025latent} uses optical flow as an
embodiment-agnostic action representation that implicitly enforces forward
consistency. Our contribution is to apply the cycle-consistency principle
within a unified diffusion denoiser whose policy, world-model, and
inverse-dynamics heads share a single set of parameters: cycle consistency
in this shared latent space provides a natural self-supervised objective
for action-free video without requiring separate IDM or WM modules, and
gradients from the cycle directly shape the policy backbone.

\paragraph{Diffusion policies and unified video–action models.}
Diffusion policies~\citep{chi2023diffusion, ze20243d} have emerged as
a strong paradigm for visuomotor control. Recent work increasingly adapts
pretrained video models for manipulation: some methods fine-tune video
models and attach separate action modules~\citep{liang2025video, hu2024vpp,
yang2025roboenvision, feng2025vidar, zhong2025flowvla}, while others train
unified video-action models from scratch~\citep{li2025uva, zhu2025uwm}.
Vision-language-action models such as RT-2~\citep{brohan2023rt2},
OpenVLA~\citep{kim2024openvla}, $\pi_0$~\citep{black2024pi0},
$\pi_{0.5}$~\citep{intelligence2025pi05}, UniVLA~\citep{bu2025univla}, and
CogVLA~\citep{li2025cogvla} fine-tune image-text backbones on robot data
but lack strong temporal priors. Most directly relevant, Cosmos
Policy~\citep{kim2025cosmospolicy} fine-tunes the Cosmos-Predict2 video
foundation model into a unified policy, world model, and value function via
latent frame injection. Other unified-dynamics
approaches~\citep{sutton1991dyna, janner2019mbpo, hafner2023dreamerv3,
hansen2023tdmpc2, zheng2025flare, jain2025sailor} maintain distinct policy,
world-model, and value modules trained from scratch. We adopt Cosmos
Policy's unified parameterization and exploit the shared latent space
across heads to introduce a cycle-consistency objective on action-free
video, an axis along which prior work has not extended this architecture.

\subsection{Training details.}

\subsubsection{Datasets.}

\textbf{RoboCasa.}
RoboCasa~\citep{nasiriany2024robocasa} consists of $24$ static kitchen
manipulation tasks using a Franka Emika Panda arm. Although the
benchmark includes $50$ human demonstrations per task and additional
MimicGen-generated demonstrations~\citep{mandlekar2023mimicgen}, we
train using only the $50$ human demonstrations to evaluate data
efficiency. Each task is evaluated over $50$ trials across five
scenes ($10$ trials per scene), with unseen object instances and some
test scenes containing visual styles not present during training.

\textbf{LIBERO.}
LIBERO~\citep{liu2024libero} is a Franka manipulation benchmark with
four suites---LIBERO-Spatial, LIBERO-Object, LIBERO-Goal, and
LIBERO-Long---evaluating generalization to new spatial layouts,
objects, language goals, and long-horizon tasks. Each suite contains
$10$ tasks with $50$ demonstrations per task. We follow the evaluation
setup of Cosmos Policy~\citep{kim2025cosmospolicy}.

\begin{figure}
\centering
\includegraphics[width=1.0\linewidth, trim={0cm 113cm 19cm 0cm}, clip]{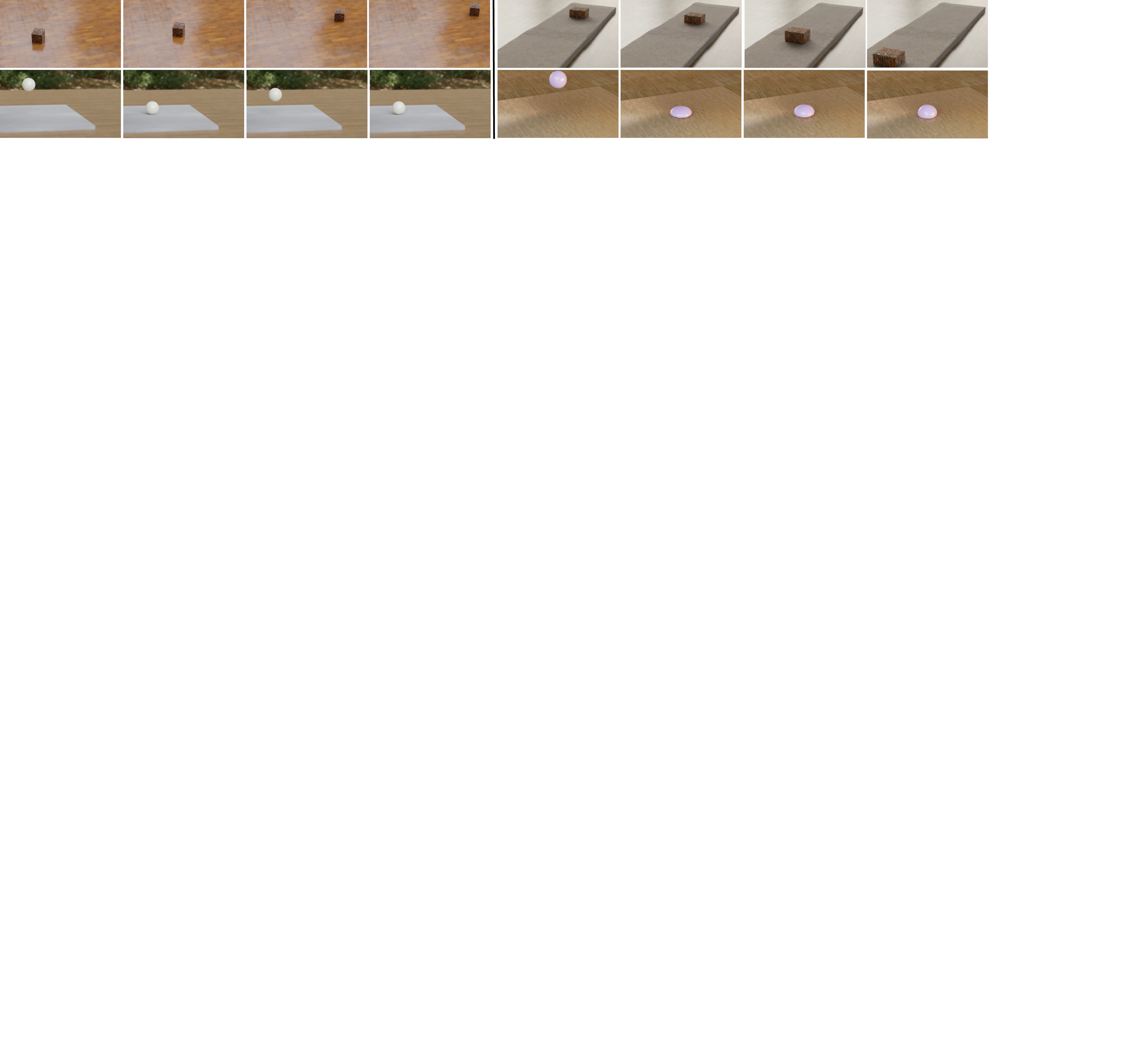}
\vspace{-0.5cm}
\caption{Example visualizations from the PhyCo dataset~\citep{narayanan2026phyco}, illustrating controlled variations in key physical attributes, including friction, restitution, applied force, and deformation.}
\label{fig:phyco_dataset}
\end{figure}

\paragraph{PhyCo Dataset:} We instantiate the action-free corpus $\mathcal{D}_{\text{U}}$ with the PhyCo
dataset~\citep{narayanan2026phyco}, a large-scale synthetic corpus of over 100K
photorealistic clips generated with Kubric, PyBullet, and Blender
(Fig.~\ref{fig:phyco_dataset}). Each clip systematically varies one or more of four
physical attributes—friction, restitution, deformation, and applied
force—across six canonical interaction regimes spanning rigid sliding,
elastic rebound, gravity-driven soft drops, deformable impacts, and
multi-body collisions. Object color, surface material, camera placement, and
HDRI illumination are independently randomized across 50 environments, so
visual appearance is decoupled from the underlying dynamics. This
factorization is precisely what $\mathcal{L}_{\text{cycle}}$ requires: the same
physical attribute is observed under widely varying visual conditions,
forcing the inverse-dynamics and world-model heads to explain transitions
through controllable latent actions rather than appearance correlations,
which is the property the cycle loss is designed to reward. Unless noted
otherwise, we draw a random subset of 2K clips as $\mathcal{D}_{\text{U}}$
for all experiments.

\paragraph{Something-Something v2 (SSv2)}~\citep{goyal2017something} is a large-scale crowdsourced video dataset of $\sim$$220$K clips depicting humans performing $174$ everyday hand-object interaction templates, such as ``pushing X from left to right,'' ``putting X behind Y,'' ``moving X closer to Y,'' or ``pretending to pick X up.'' Each template is instantiated by many crowd workers using arbitrary household objects, viewpoints, and lighting, producing rich variation in scene composition, hand morphology, object identity, and motion style while preserving the underlying interaction semantics. Crucially for action-free policy learning, SSv2 was designed around \emph{action concepts}---the templates target specific manipulation primitives rather than passive scenes---so the corpus is densely populated with goal-directed contact events even though no robot embodiment, joint trajectories, or controlled physical parameters are recorded. We use SSv2 as our most out-of-distribution unlabeled corpus: it shares neither robot embodiment with the labeled demonstrations nor controlled physics with PhyCo, yet its sheer diversity of human manipulation provides a strong test of whether the cycle objective extracts useful structure from any sufficiently rich source of physical interaction.

\subsection{Real-World Robot Experiments}
\label{app:real-env}

\begin{figure}[t]
\centering
\includegraphics[width=\linewidth]{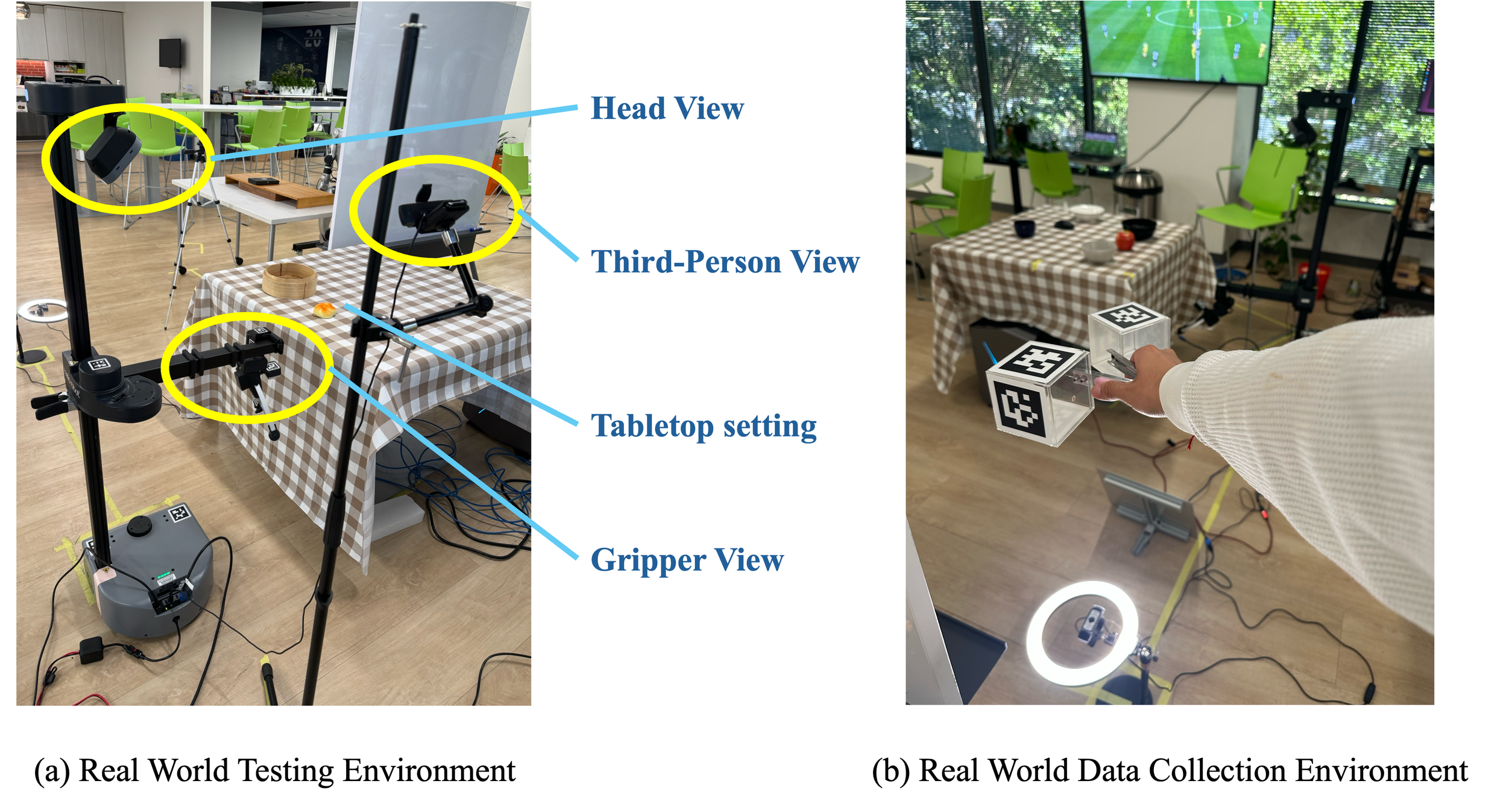}
\caption{\textbf{Left:} Stretch~3 with the three camera views: head view, third-person view on a fixed mount, and egocentric gripper view. \textbf{Right:} Teleoperation with the ArUco-marker cube tracked by a ring-lit webcam.}
\label{fig:real-env}
\end{figure}

We build a real-world environment to evaluate multiple tabletop manipulation in a dynamic and everyday setting (Fig.~\ref{fig:real-env}). It uses the Hello Robot Stretch~3 platform.

\paragraph{Scene.}
The workspace is a table in an open office lounge, covered with a brown-and-white gingham tablecloth. The patterned cloth gives a textured background that is not trivially segmentable. On the table are household objects in varied colors, shapes and materials: a white ceramic bowl, a black bowl, a dark mug, and an apple. We mark the robot's base footprint and the table position on the floor with tape, so the robot–table pose stays the same across sessions and episodes can be reset repeatably.

\paragraph{Camera configuration.}
We record three synchronized RGB streams from different viewpoints:
\begin{itemize}
\item \textbf{Head view:} an Intel Realsense D435i depth camera on the robot's mast/head. It looks down at the table and shows the whole workspace, including the arm and all objects. We take the RGB observation from this camera.
\item \textbf{Third-person view:} a static external RGB Webcam camera mounted on a rigid stand (``sturdy'' view) at the table edge, facing the robot. We keep it fixed during both data collection and evaluation so the viewpoint does not drift.
\item \textbf{Gripper view (egocentric):} the wrist-mounted Intel RealSense D405. It gives a close-range view of the gripper approaching and contacting objects.
\end{itemize}

\paragraph{Teleoperation.}
We collect demonstrations with Stretch's dexterous teleoperation interface. An upward-facing webcam under a ring light tracks a handheld cube covered in ArUco markers. The operator moves the cube, and the tracked 6-DoF pose is mapped to the robot's base, lift, arm extension and wrist joints.

Here are three tasks that we collect for evaluation:
\begin{itemize}
\item \textbf{``Move apple''}: pick up the red apple on the table and place it into the black bowl.
\item \textbf{``Move cube''}: pick up the cube and place it on the black patch on the table.
\item \textbf{``Move food''}: pick up the orangish food item and place it to the wooden basket.
\end{itemize}

\paragraph{Environmental variation.}
The environment is deliberately left uncontrolled. Lighting comes mainly from natural light through large windows and changes over the day. The background contains distractors: chairs and furniture, people walking by, and a television playing video. We keep these conditions during evaluation to test how the learned latent actions hold up under real-world appearance changes.

\paragraph{Training cosmos policy and Recycle on robot benchmark.}

We collected around 100 rollouts for each task: move apple, move cube, move food. Then using the dataset we trained baseline CP and ReCycle on top of that. The details are provided below.

\paragraph{Training.}
All policies are Cosmos Policy models~\cite{kim2025cosmospolicy} initialized from the generic Cosmos-Predict2-2B Video2World checkpoint (480p, 16\,fps). They use the three-camera latent layout of the ALOHA configuration: 11 latent frames holding the current and future proprioception, the three camera views, a 50-step action chunk, and a value estimate. Images are resized to $224{\times}224$ with image augmentation, and T5 embeddings of the task instruction are used for conditioning.
Each model is trained for 10{,}000 iterations with an effective batch size of 128 (Move Apple and Move Cube: 4 H100 GPUs $\times$ 16 samples $\times$ 2 gradient-accumulation steps; Move Food: 2 GPUs $\times$ 16 $\times$ 4). We use a learning rate of $10^{-4}$ with the default Cosmos Policy schedule.
For each task we train two models with identical data and hyperparameters: the \emph{baseline}, trained with the standard Cosmos Policy objective, and \emph{ReCycle}, which adds the cycle-consistency loss with $\lambda_{\mathrm{cycle}}{=}1$.
On the real robot, the unlabeled video for ReCycle comes from the task's own demonstrations with their actions stripped. One eighth of each batch is drawn from this action-free stream. The inverse-dynamics pass infers actions for these clips, and the forward-dynamics pass must reconstruct the observed future frames from those inferred actions.

\paragraph{Inference.}
The policy runs on a remote GPU server and communicates with the robot over a websocket (msgpack) interface. At each query, the robot sends the three camera images, the 8-D joint state, and the instruction. The server returns a 50-step chunk of absolute joint targets, sampled with 5 action-denoising steps.
The robot executes the first 15 targets open-loop at 15\,Hz (1\,s) and then re-queries.
For safety, each commanded target is clamped to within 0.03 of the current joint position per control tick. Execution also stops if the server returns non-finite actions.

\begin{figure}[t]
\centering
\includegraphics[width=\linewidth]{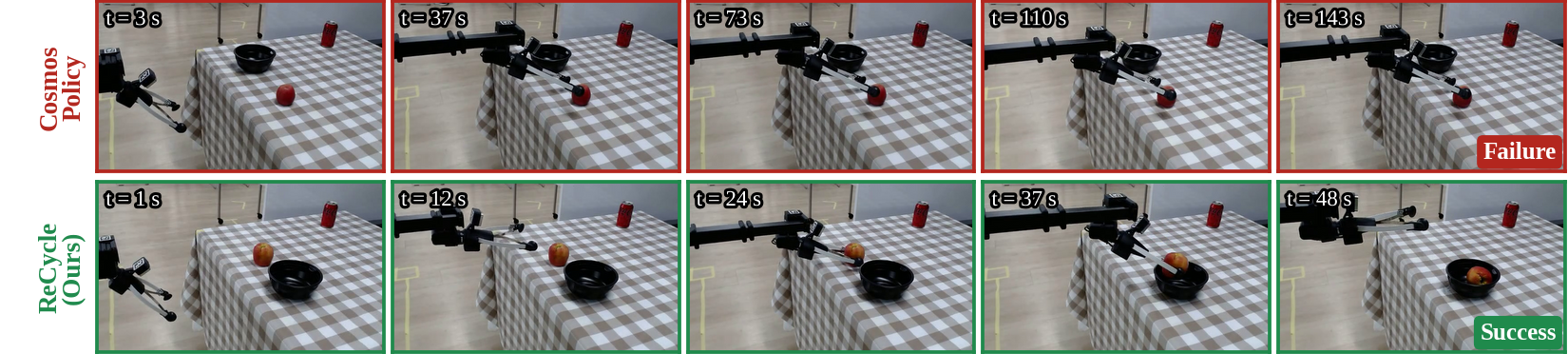}
\caption{Rollout comparison on the move-apple task: Cosmos Policy (top, failure) and ReCycle (bottom, success).}
\label{fig:apple_1}
\end{figure}

\begin{figure}[t]
\centering
\includegraphics[width=\linewidth]{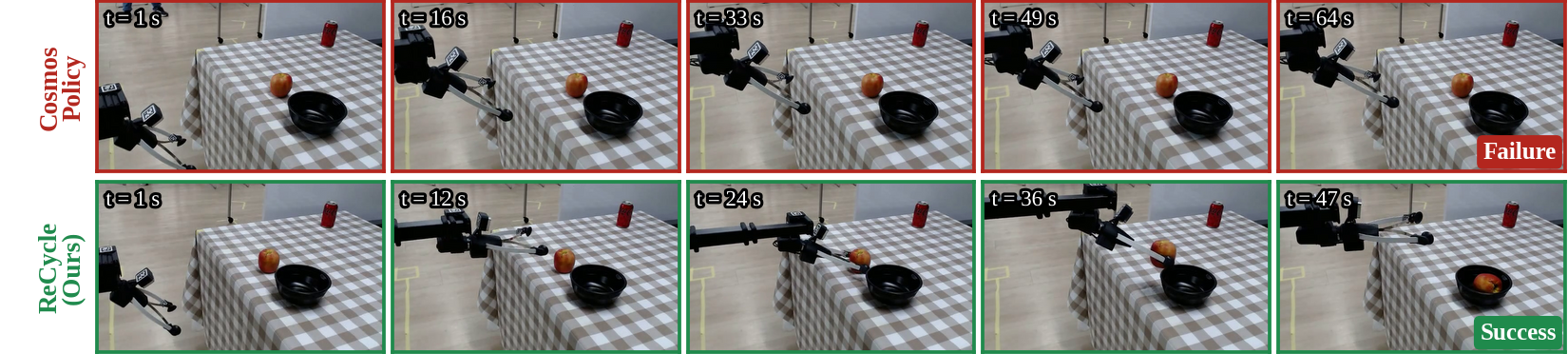}
\caption{Rollout comparison on the move-apple task: Cosmos Policy (top, failure) and ReCycle (bottom, success).}
\label{fig:apple_2}
\end{figure}

\begin{figure}[t]
\centering
\includegraphics[width=\linewidth]{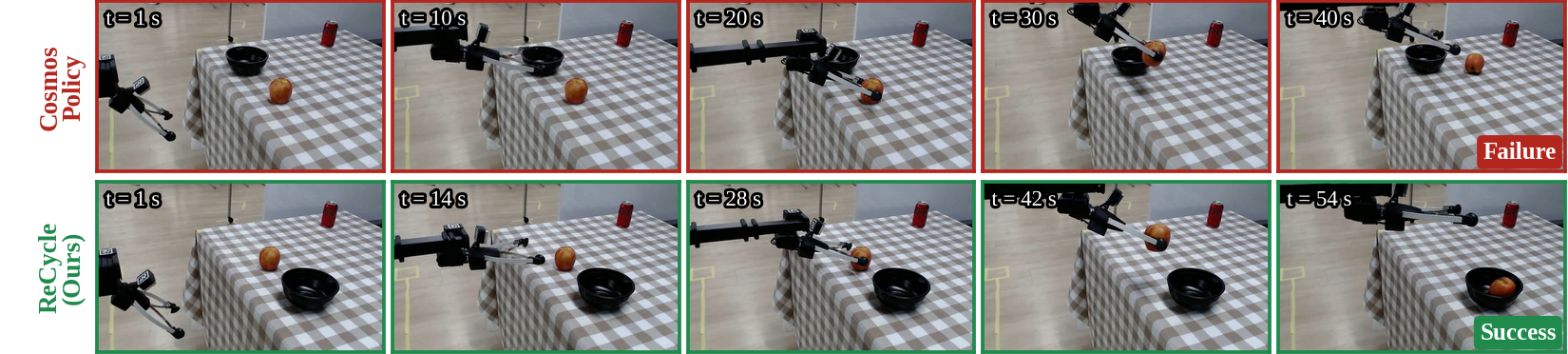}
\caption{Rollout comparison on the move-apple task: Cosmos Policy (top, failure) and ReCycle (bottom, success).}
\label{fig:apple_3}
\end{figure}

\begin{figure}[t]
\centering
\includegraphics[width=\linewidth]{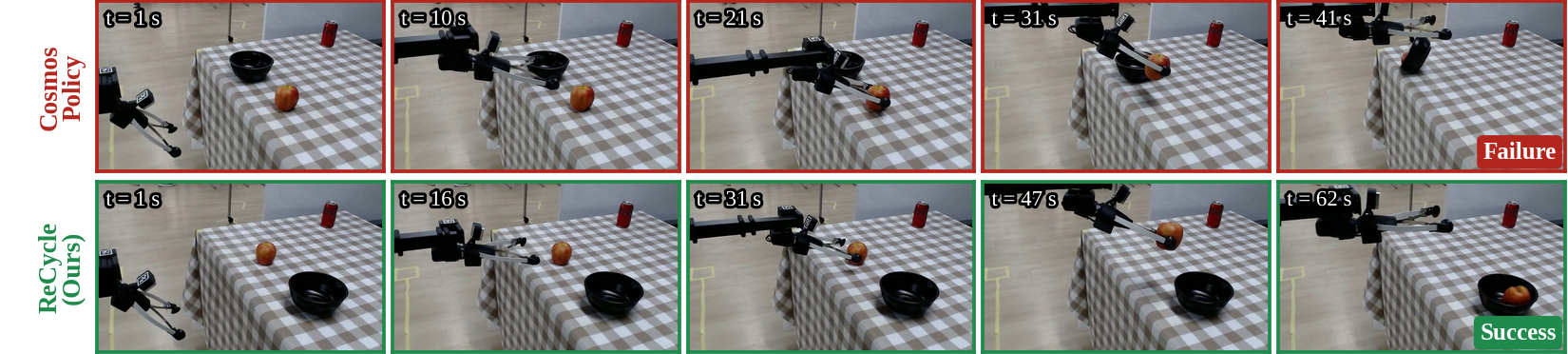}
\caption{Rollout comparison on the move-apple task: Cosmos Policy (top, failure) and ReCycle (bottom, success).}
\label{fig:apple_4}
\end{figure}

\begin{figure}[t]
\centering
\includegraphics[width=\linewidth]{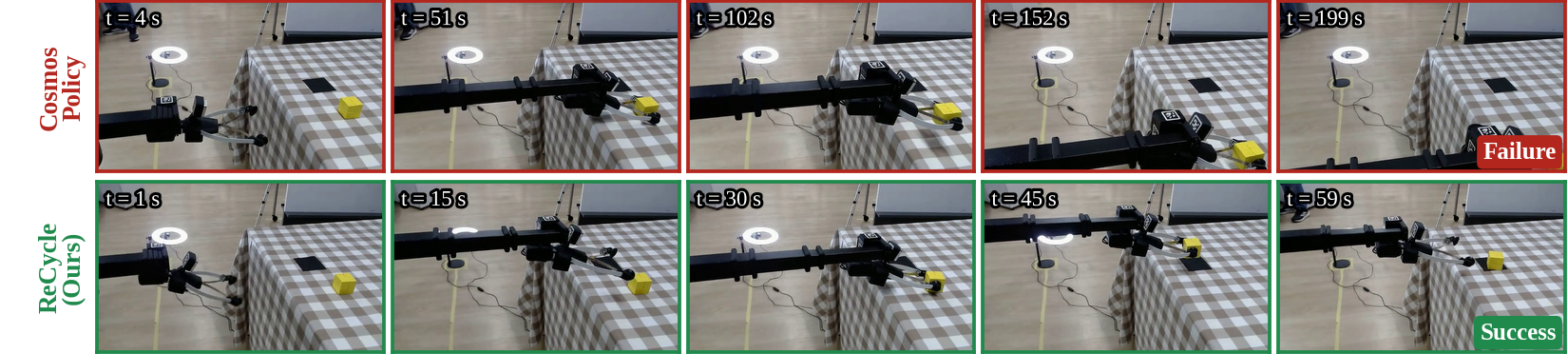}
\caption{Rollout comparison on the move-cube task: Cosmos Policy (top, failure) and ReCycle (bottom, success).}
\label{fig:cube_1}
\end{figure}

\begin{figure}[t]
\centering
\includegraphics[width=\linewidth]{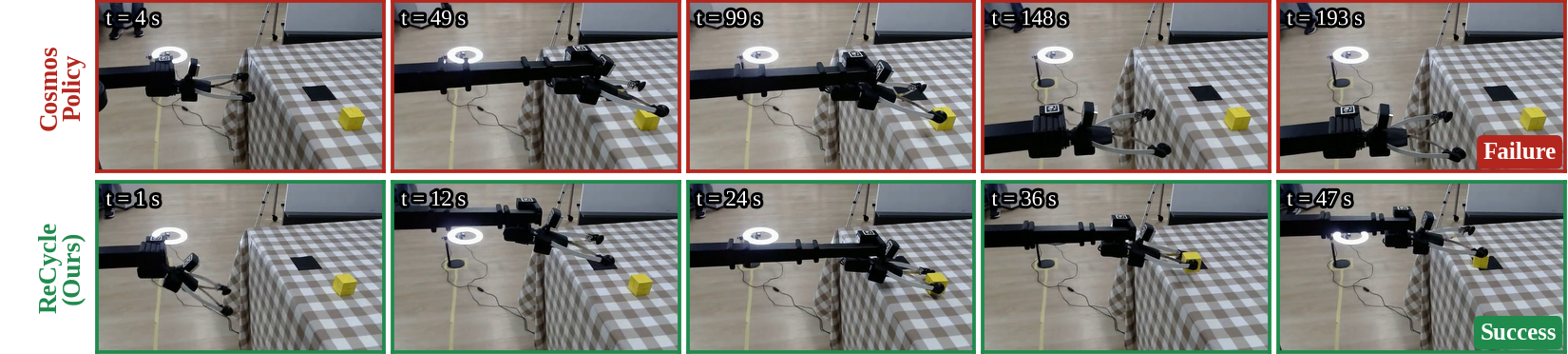}
\caption{Rollout comparison on the move-cube task: Cosmos Policy (top, failure) and ReCycle (bottom, success).}
\label{fig:cube_2}
\end{figure}

\begin{figure}[t]
\centering
\includegraphics[width=\linewidth]{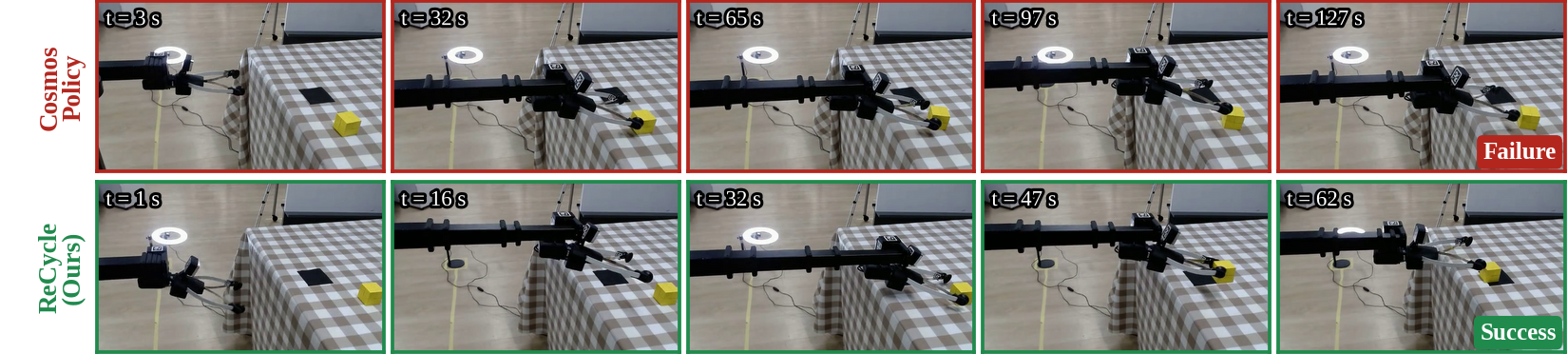}
\caption{Rollout comparison on the move-cube task: Cosmos Policy (top, failure) and ReCycle (bottom, success).}
\label{fig:cube_3}
\end{figure}

\begin{figure}[t]
\centering
\includegraphics[width=\linewidth]{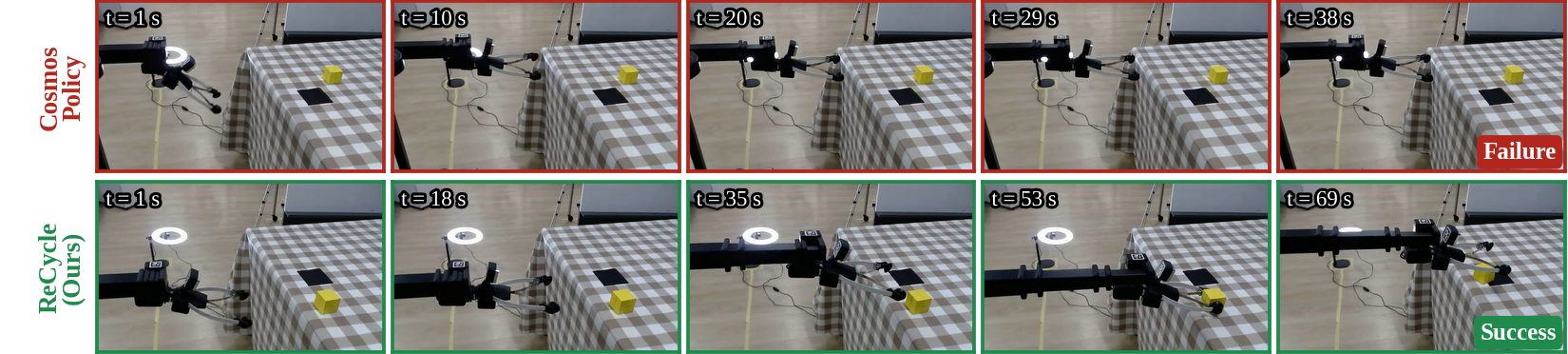}
\caption{Rollout comparison on the move-cube task: Cosmos Policy (top, failure) and ReCycle (bottom, success).}
\label{fig:cube_4}
\end{figure}

\begin{figure}[t]
\centering
\includegraphics[width=\linewidth]{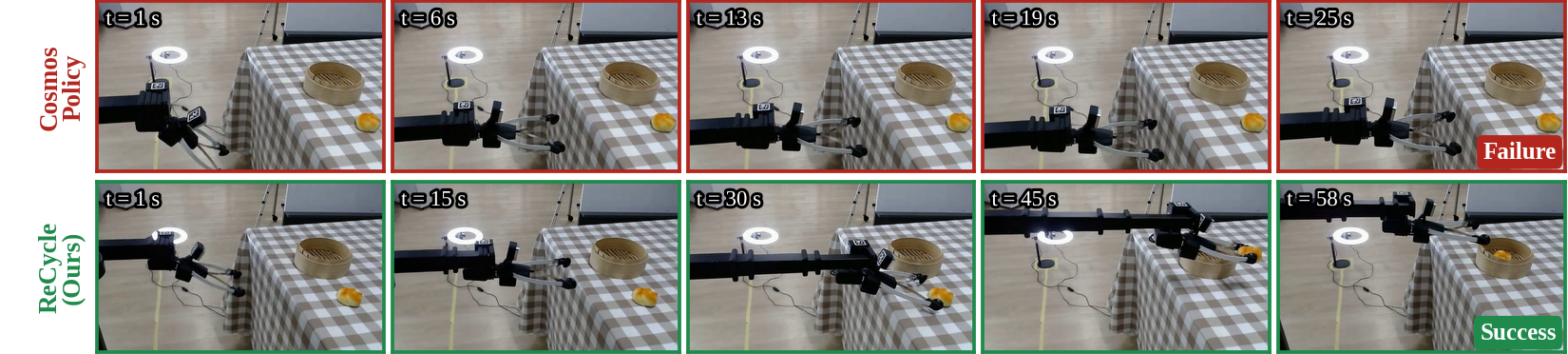}
\caption{Rollout comparison on the move-food task: Cosmos Policy (top, failure) and ReCycle (bottom, success).}
\label{fig:food_1}
\end{figure}

\begin{figure}[t]
\centering
\includegraphics[width=\linewidth]{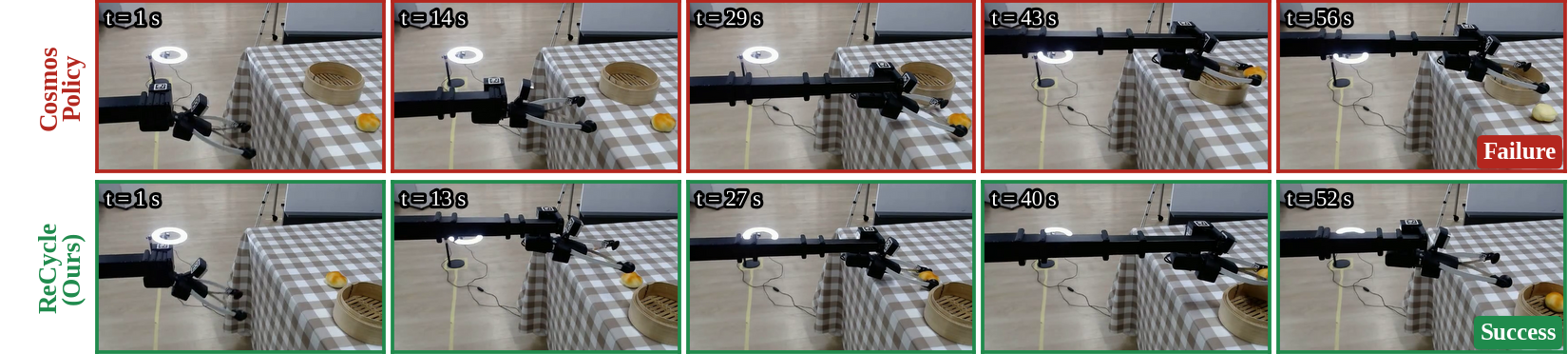}
\caption{Rollout comparison on the move-food task: Cosmos Policy (top, failure) and ReCycle (bottom, success).}
\label{fig:food_2}
\end{figure}

\begin{figure}[t]
\centering
\includegraphics[width=\linewidth]{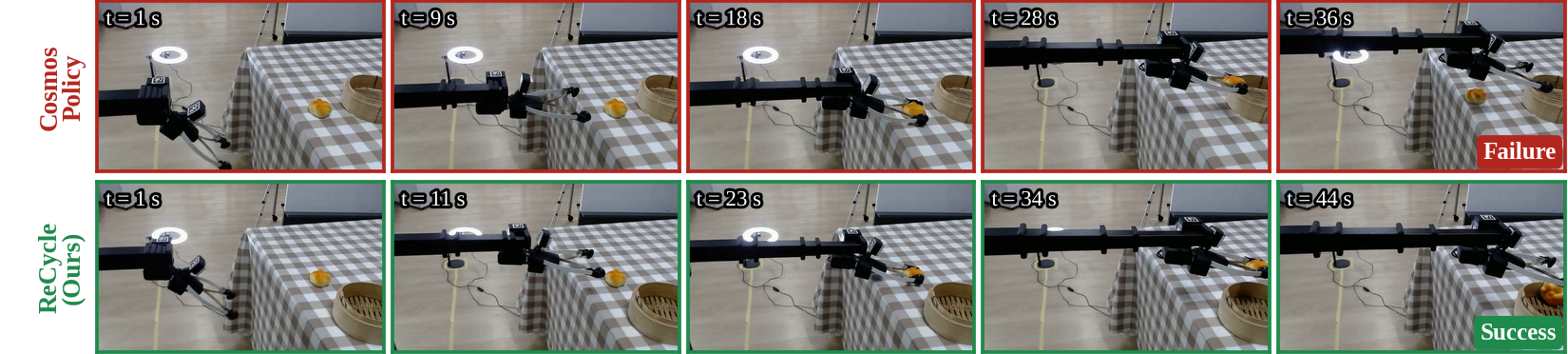}
\caption{Rollout comparison on the move-food task: Cosmos Policy (top, failure) and ReCycle (bottom, success).}
\label{fig:food_3}
\end{figure}

\begin{figure}[t]
\centering
\includegraphics[width=\linewidth]{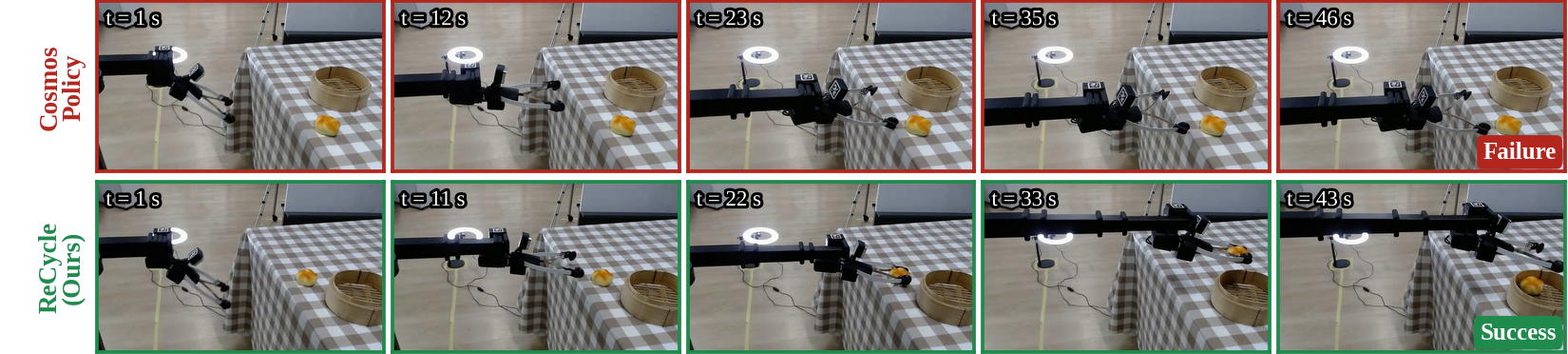}
\caption{Rollout comparison on the move-food task: Cosmos Policy (top, failure) and ReCycle (bottom, success).}
\label{fig:food_4}
\end{figure}

\paragraph{Evaluation.}
Each policy is evaluated for 20 trials per task, with object and robot initial poses varied across positions. The same initial configurations are used for the baseline and ReCycle.
A trial is successful if the object (apple, cube, food) ends in the target (bowl, pad, basket) within 3000 steps.
We report success rates in Table~\ref{tab:real_robot_sr}. Some rollout comparisons are provided in Fig.~\ref{fig:apple_1}, Fig.~\ref{fig:apple_2}, Fig.~\ref{fig:apple_3}, Fig.~\ref{fig:apple_4}, Fig.~\ref{fig:cube_1}, Fig.~\ref{fig:cube_2}, Fig.~\ref{fig:cube_3}, Fig.~\ref{fig:cube_4}, Fig.~\ref{fig:food_1}, Fig.~\ref{fig:food_2}, Fig.~\ref{fig:food_3}, Fig.~\ref{fig:food_4}. More rollout videos are on the \href{https://aniket004.github.io/ReCycle}{project page}.

\subsection{Hyperparameter and design ablations.}

We further verify that each design choice in our method is load-bearing rather than incidental.

\textbf{Curriculum warmup length} (Tab.~\ref{tab:curriculum_warmup}): we vary $T_{\text{warm}}$ between $0$ and $44$k iterations within a fixed $45$k-iteration budget. Performance rises from $33.21\%$ at $T_{\text{warm}}=0$ (cycle gradients destabilize the backbone before action features form) to $79.17\%$ at $T_{\text{warm}}=40$k, then drops slightly at $44$k where insufficient cycle iterations remain to shape the dynamics representation---confirming that curriculum scheduling is not just a convenience but the gating condition for the auxiliary objective.

\begin{table}[h]
\centering
\small
\caption{Sensitivity to curriculum warmup length on RoboCasa ($24$ tasks, $10$ episodes per task). Total training is held fixed at $45$k iterations; $T_{\text{warm}}$ controls how long the policy trains on $\mathcal{L}_{\text{policy}}$ alone before $\mathcal{L}_{\text{cycle}}$ activates. Too short ($\leq$$20$k) lets cycle gradients destabilize the backbone before action features form; too long ($\geq$$44$k) leaves insufficient cycle iterations to shape the dynamics representation.}
\label{tab:curriculum_warmup}
\begin{tabular}{lc}
\toprule
$T_{\text{warm}}$ & Success rate (\%) \\
\midrule
$0$ (no curriculum) & $33.21$ \\
$10$k & $50.73$ \\
$20$k & $60.12$ \\
$30$k & $68.38$ \\
$40$k (ours) & $\mathbf{79.17}$ \\
$44$k (cycle for $1$k iter) & $78.25$ \\
\bottomrule
\end{tabular}
\end{table}

\textbf{Mixup coefficient $\alpha$} (Tab.~\ref{tab:mixup_alpha}): we sweep $\alpha \in \{0.05, 0.2, 1.0\}$ and find a flat plateau around $\alpha=0.2$ ($79.17\%$), with degradation at both extremes---small $\alpha$ approximates an unmixed pair (under-bridging the domain gap), large $\alpha$ pushes toward $\lambda \approx 0.5$ (over-blending and corrupting the cycle target)---indicating the method is robust to small mixup-strength perturbations but does require some blending.

\begin{table}[h]
\centering
\small
\caption{Effect of mixup coefficient $\alpha$ on RoboCasa, with $\lambda \sim \text{Beta}(\alpha,\alpha)$. Larger $\alpha$ pulls the mixing distribution toward $\lambda=0.5$ (heavy blending); $\alpha \to 0$ makes the distribution bimodal at $\{0,1\}$ (mostly unmixed). $\alpha = \infty$ corresponds to the no-mixup configuration in Tab.~\ref{tab:loss_ablation}.}
\label{tab:mixup_alpha}
\begin{tabular}{lc}
\toprule
$\alpha$ & Success rate (\%) \\
\midrule
$0.05$ & $50.43$ \\
$0.2$ (ours) & $\mathbf{79.17}$ \\
$1.0$ & $64.50$ \\
\bottomrule
\end{tabular}
\end{table}

\textbf{Loss-weight sensitivity} (Tab.~\ref{tab:loss_weights}): sweeping $\lambda_{\text{cycle}}$ over $\{0.0, 0.5, 1.0\}$ and $\lambda_{\text{var}}$ over $\{0.0, 0.5, 1.0\}$ shows the method is robust within a factor of two of the chosen values ($\lambda_{\text{cycle}}=1.0$, $\lambda_{\text{var}}=0.5$), with $<$$1$~pp variation across the sweep---ruling out the concern that the result depends on precise loss-weight tuning. 

\begin{table}[h]
\centering
\small
\caption{Loss-weight sensitivity on RoboCasa.}
\label{tab:loss_weights}
\begin{tabular}{l l | c}
\toprule
$\lambda_{\text{cycle}}$ & $\lambda_{\text{var}}$ & SR (\%) \\
\midrule
$1.0$ & $0.0$ & $40.30$ \\
$0.0$ & $1.0$ & $35.78$ \\
$0.5$ & $1.0$ & $64.72$ \\
$1.0$ & $0.5$ & $\mathbf{79.17}$ \\
\bottomrule
\end{tabular}
\end{table}

\subsection{Discussions}

\paragraph{Loss-component ablation and policy/cycle trade-off.}
Because the policy, world-model, and inverse-dynamics heads share a
single set of parameters, $\mathcal{L}_{\text{policy}}$ and
$\mathcal{L}_{\text{cycle}}$ update the same representation and can
pull it in conflicting directions: the former optimizes for features
that map labeled observations to ground-truth actions, the latter for
features that explain transitions on the out-of-domain PhyCo
distribution. Tab.~\ref{tab:loss_ablation} makes this trade-off
quantitatively explicit.
Activating $\mathcal{L}_{\text{cycle}}$ from iteration zero collapses success from 73.75\% to 40.30\%, because cycle gradients destabilize the backbone before reliable action features form. The warm start recovers 62.18\%, slot-wise mixup raises it to 78.50\% by narrowing the visual domain gap, and variance reweighting yields the final 79.17\%.
Each component therefore addresses a distinct failure mode---temporal
scheduling, distributional alignment, and gradient
stabilization--and we conclude that the central challenge in using
action-free video for diffusion-policy training is not designing a
useful auxiliary objective but \emph{scheduling} it so it complements
rather than competes with the supervised signal.

\subsection{Visualizations}
\begin{figure}[t]
\centering
\includegraphics[scale=0.35]{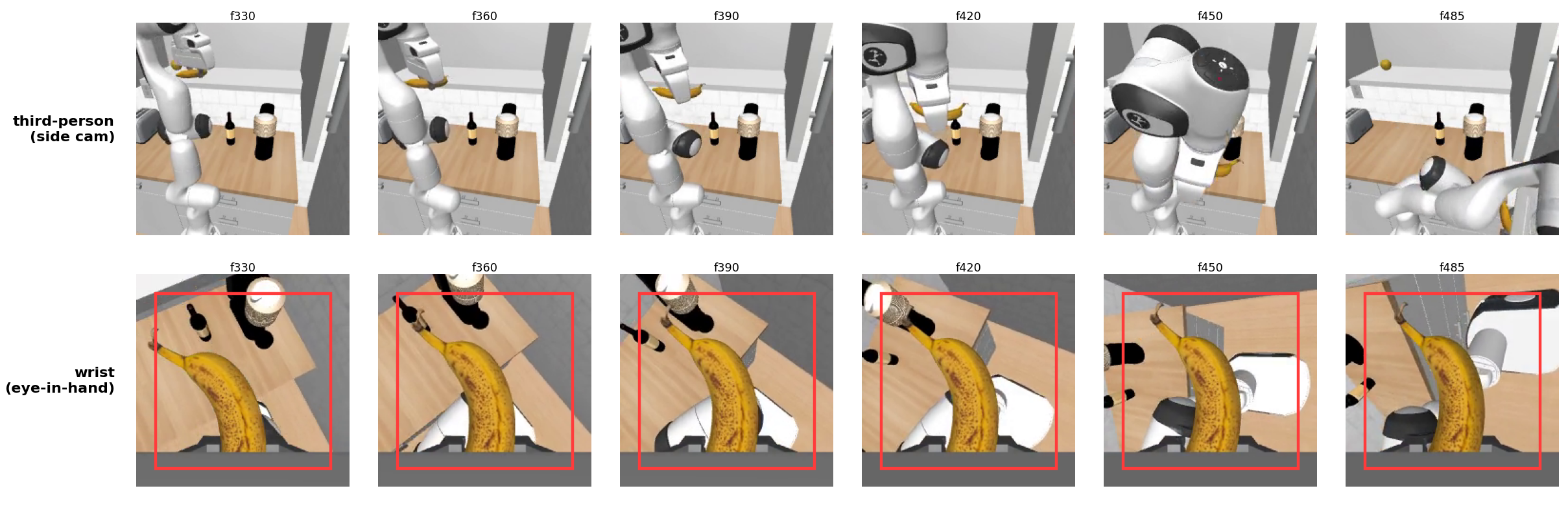}
\caption{Object toggling under high friction (RoboCasa task
\texttt{PnPCabToCounter}, ep.\ 8). Once the gripper releases
the banana, $\mu=2.0$ (2$\times$ nominal) prevents a clean
settle. The banana keeps catching on the counter while the
still-moving gripper drags it through stick-slip cycles, so
its yaw snaps frame-to-frame in the wrist view
($\approx$$30^\circ \to 60^\circ \to 100^\circ \to 130^\circ$
between $f_{330}$ and $f_{485}$). The late-rollout motion
signal in the wrist panel is $\approx$$7.5$---about
$5\times$ higher than any other clip in the entire
sweep---confirming the toggle artifact is friction-driven,
not a policy idiosyncrasy.}
\label{fig:banana_friction_toggle_1}
\end{figure}

\begin{figure}[t]
\centering
\includegraphics[scale=0.35]{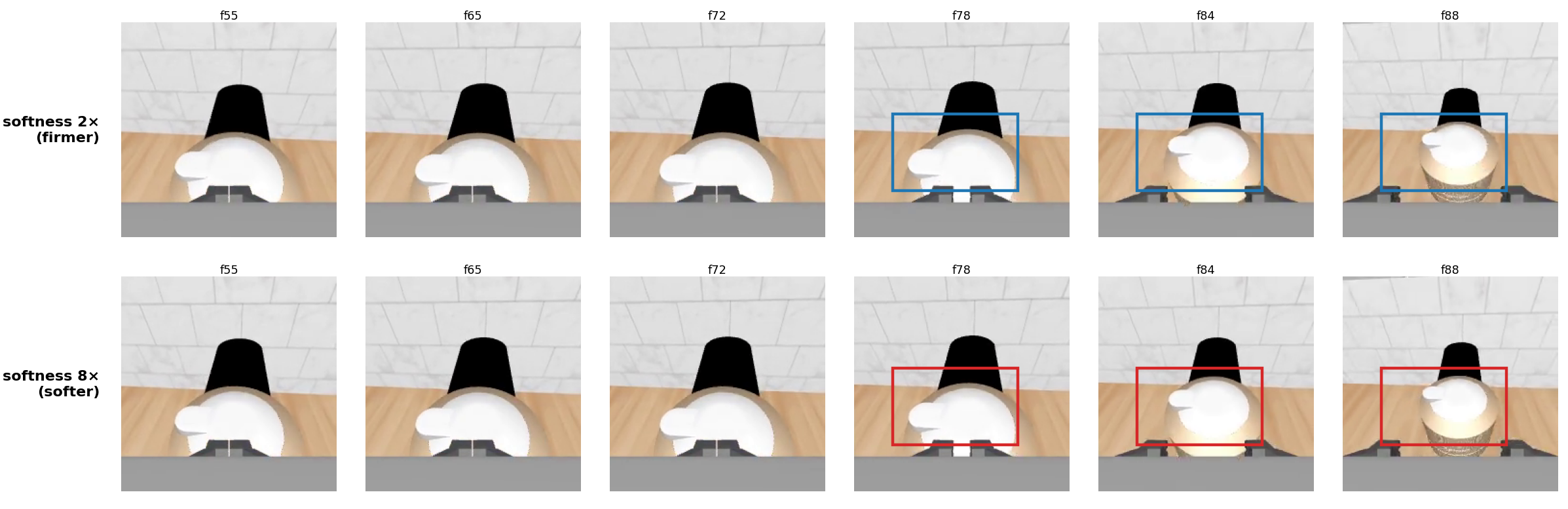}
\caption{Compliant-button physics, softness $2\times$ vs.\ $8\times$
(RoboCasa task \texttt{CoffeePressButton}, ep.\ 0). MuJoCo's
softness is the inverse of effective contact stiffness, so
increasing it lets the button-spring deflect further before
reacting. Around $f_{72}\to f_{88}$ the gripper is in
contact with the button (boxed). At softness $=8\times$
(bottom row) the gripper visibly indents the button deeper
into the dome and continues to descend after the firmer
$2\times$ run has already bottomed out---by $f_{88}$ the
button cap is clearly squashed against the machine body in
the soft case but still upright in the firm case. Both
episodes complete the press, but the contact event under
high softness lasts longer and the spring keeps relaxing
through the final frames.}
\label{fig:button_softness_1}
\end{figure}

\begin{figure}[t]
\centering
\includegraphics[width=\linewidth]{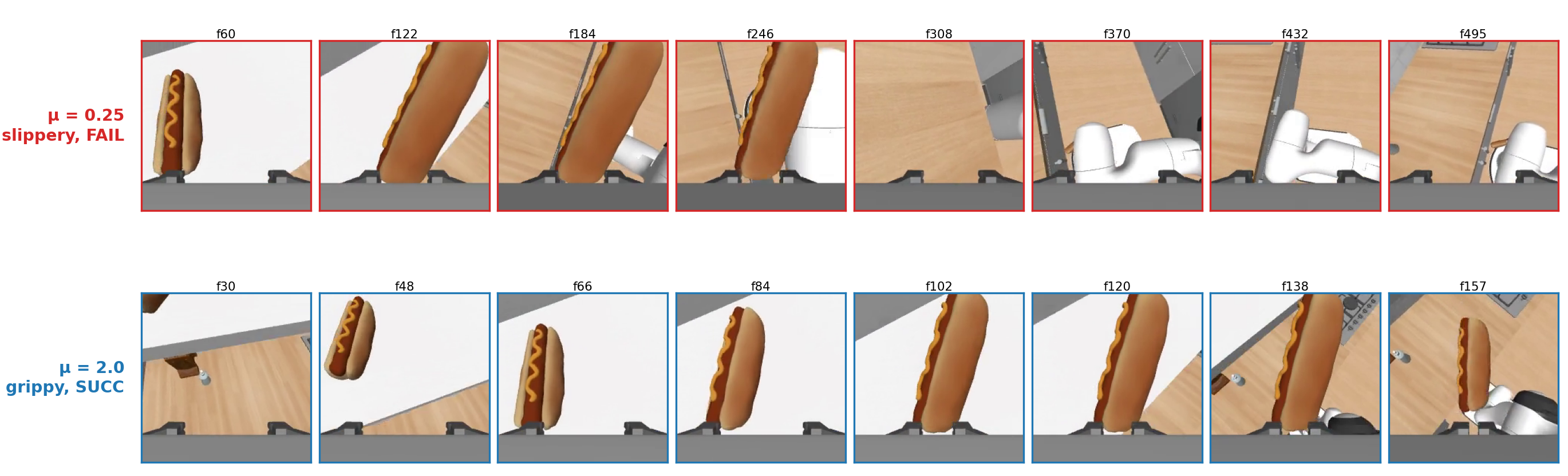}
\caption{Object dragging is more visible at low friction (hot-dog
placement, \texttt{PnPCabToCounter} ep.\ 7). Wrist
(eye-in-hand) frames from the same scene and policy,
differing only in $\mu$. Top ($\mu=0.25$, slippery): the
hot dog is in the gripper at $f_{60}$ and $f_{122}$ but has
slipped out by $f_{184}$; the gripper view is empty for
every later frame, and the policy uses the full $500$-frame
budget without ever placing cleanly (FAIL). Bottom
($\mu=2.0$, grippy): the hot dog stays locked from $f_{30}$
through $f_{138}$ and is set down at $f_{157}$, completing
the place in $162$ frames (SUCCESS). Because $\mu$ in
MuJoCo applies to all tangential contacts, lowering it
simultaneously degrades gripper-object retention and
surface stability---the slippery rollout is over $3\times$
longer and visibly fails because the object drags out of
the gripper rather than following the planned trajectory.}
\label{fig:hotdog_friction_1}
\end{figure}

\begin{figure}[t]
\centering
\includegraphics[width=\linewidth]{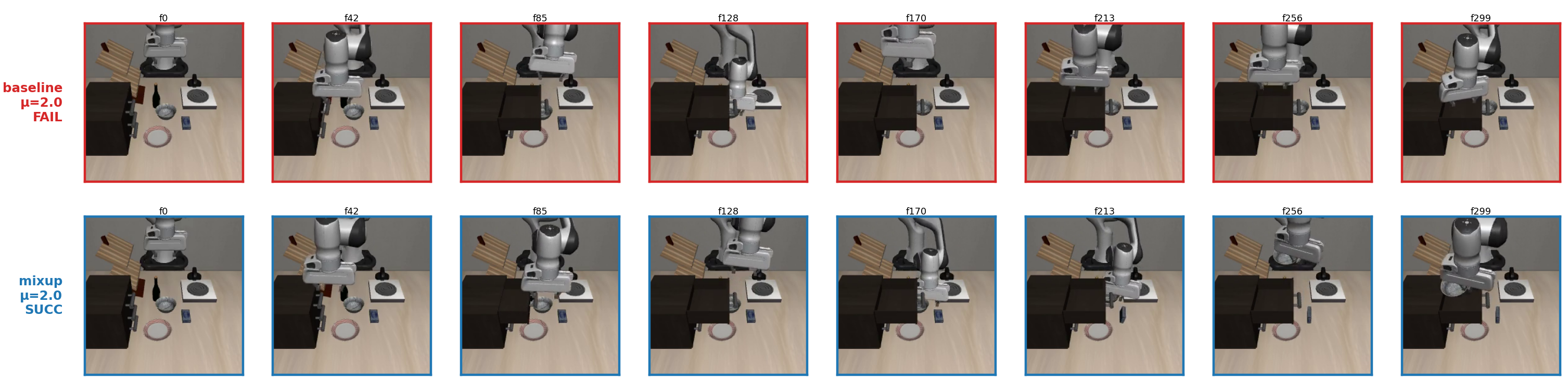}
\caption{LIBERO-Goal task: open drawer \& place bowl ($\mu=2.0$,
soft $=1.0$). At high tangential friction the bowl sticks
to the gripper / drawer lip during the insertion phase;
the baseline loses contact alignment and times out (FAIL),
while ReCycle completes the same conditioned trajectory
with a clean release into the drawer (SUCCESS).}
\label{fig:libero_1_1}
\end{figure}

\begin{figure}[t]
\centering
\includegraphics[width=\linewidth]{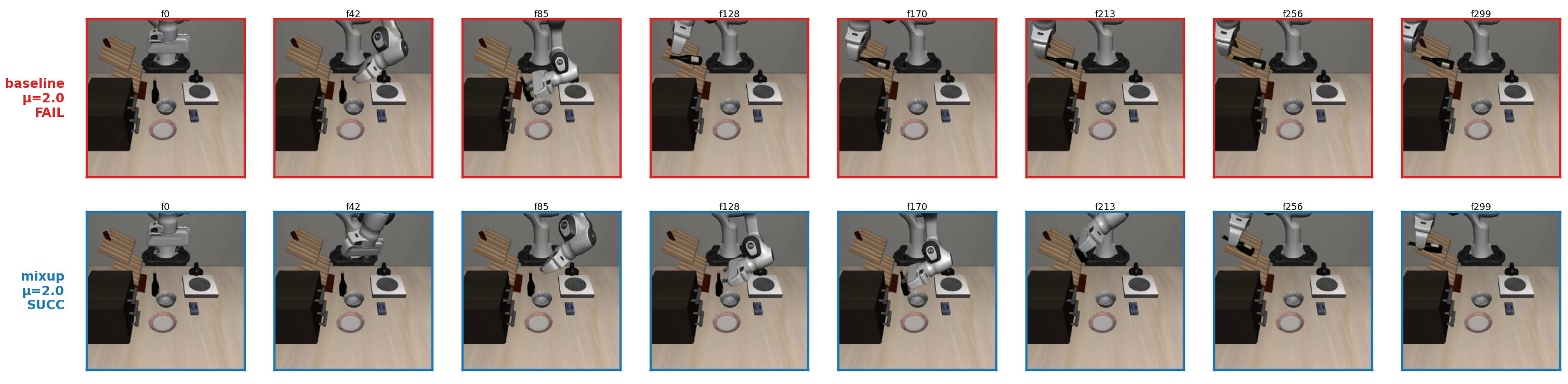}
\caption{LIBERO-Goal task: wine bottle on rack ($\mu=2.0$,
soft $=1.0$). High $\mu$ makes the bottle harder to re-seat
on the narrow rack without rocking off; the baseline fails
to stabilize the final placement, while ReCycle succeeds
on the identical episode index.}
\label{fig:libero_2_1}
\end{figure}

\begin{figure}[t]
\centering
\includegraphics[width=\linewidth]{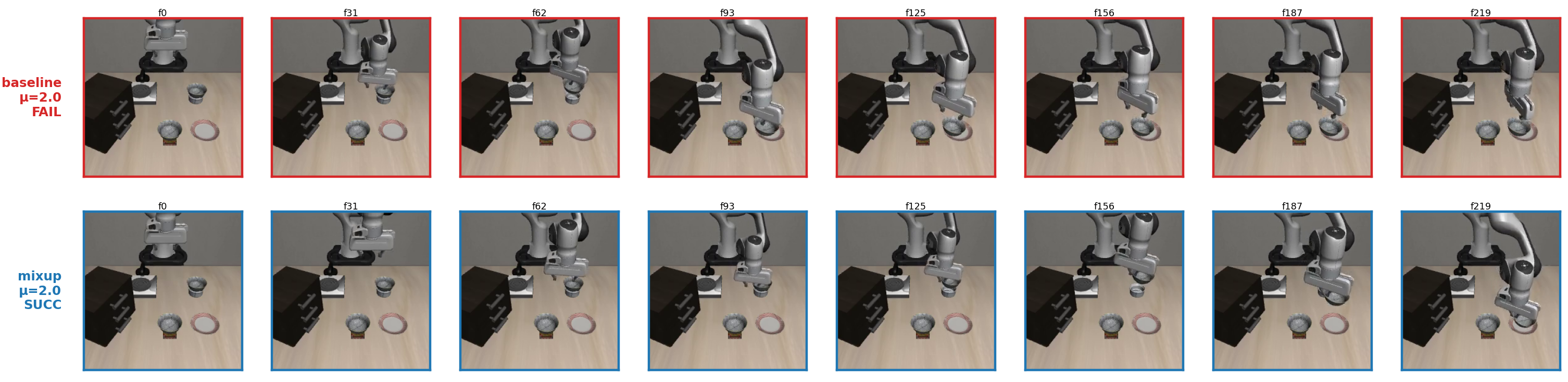}
\caption{LIBERO-Spatial task: black bowl on ramekin ($\mu=2.0$,
soft $=1.0$). Elevated friction changes how the bowl
slides on the ramekin during the final alignment. The
baseline episode fails; ReCycle completes the same
indexed rollout.}
\label{fig:libero_3_1}
\end{figure}

We provide more visualizations in Fig.~\ref{fig:banana_friction_toggle_1}, Fig.~\ref{fig:button_softness_1}, Fig.~\ref{fig:hotdog_friction_1}, Fig.~\ref{fig:libero_1_1}, Fig.~\ref{fig:libero_2_1}, Fig.~\ref{fig:libero_3_1}.

\subsection{Interpretability: Probing the latent action space for physical structure.}
\label{sec:inter}
A cycle-consistent video objective should push the inverse-dynamics model (IDM) to encode the physical state of the world rather than surface visual appearance. We test this directly by asking whether the IDM's own latent action $\hat{a}_t$ is linearly predictive of the underlying physics parameter that produced the transition, while controlling for visual confounds. To isolate physics from appearance, we restrict each probe to a single procedurally generated Kubric scene template--holding camera, lighting, object identity, and viewpoint essentially constant--so that only one physics parameter varies across clips. We use three templates exercising different phenomena: surface friction (\texttt{friction\_slide\_flat\_v2}), drop-impact restitution (\texttt{ball\_drop\_v2}), and oblique-collision restitution (\texttt{ball\_wall\_collision}), with each clip binned into low/medium/high tertiles of the target parameter (chance accuracy $\approx$$0.33$). For every clip we run the cycle pass on three independently sampled $(t, t{+}\Delta t)$ frame pairs and average the IDM latent across the three passes, denoising the diffusion-sigma stochasticity in $\hat{a}_t$ and yielding one stable latent vector per scene. We then evaluate four representations along the $28$-block DiT--the IDM output $x_0$, blocks $14/21/27$, and the input to the final layer (\texttt{dit\_final})--using $L_2$-regularized logistic regression with stratified $5$-fold cross-validation. Linear probing is the standard sensitivity test for self-supervised representations and, on these $256$-d to $2048$-d latents, is markedly more discriminative than nearest-neighbour accuracy, which is dominated by a handful of noisy coordinates.

On the most informative layer (\texttt{dit\_final}, $d{=}2048$), ReCycle recovers the physics label substantially better than the Cosmos Policy baseline on every probe (Tab.~\ref{tab:phyco-linprobe}), with an average absolute gain of $+6.5$~pp ($+14.0\%$ relative). The largest improvement is on \texttt{ball\_drop\_v2} ($+10.2$~pp, $+25.1\%$ relative), where the underlying physics---impact restitution--is most diagnostic of the dynamics the cycle loss explicitly supervises. The pattern across the three probes mirrors the ranking we observe at evaluation: gains concentrate where the unlabeled corpus's physical variations align with the contact regime being probed.

\begin{table}[h]
\centering
\small
\caption{Linear-probe accuracy on the IDM latent action $\hat{a}_t$ (\texttt{dit\_final}, $d{=}2048$), within-template probes on Kubric. Higher is better; chance is the majority-class baseline. Both models are evaluated at iteration $45$k; ReCycle uses $\lambda_{\mathrm{cycle}}{=}1.0$, $\lambda_{\mathrm{var}}{=}0.05$, and mixup $\alpha{=}0.2$.}
\label{tab:phyco-linprobe}
\setlength{\tabcolsep}{4pt}
\begin{tabular}{llcrrrrr}
\toprule
Probe & Physics axis & $n$ & Chance & CP & ReCycle & $\Delta$ & Rel. \\
\midrule
\texttt{friction\_slide\_flat\_v2} & platform friction & 300 & 0.333 & 0.570 & 0.647 & \textcolor{blue}{$+0.077$} & $+13.5\%$ \\
\texttt{ball\_drop\_v2} & ball restitution & 157 & 0.338 & 0.407 & 0.509 & \textcolor{blue}{$+0.102$} & $+25.1\%$ \\
\texttt{ball\_wall\_collision} & wall restitution & 200 & 0.335 & 0.440 & 0.455 & \textcolor{blue}{$+0.015$} & $+3.4\%$ \\
\midrule
\textbf{Average} & & & 0.335 & \textbf{0.472} & \textbf{0.537} & \textcolor{blue}{$\mathbf{+0.065}$} & $\mathbf{+14.0\%}$ \\
\bottomrule
\end{tabular}
\end{table}

\subsection{Societal Impact}
This is a method for training robot policies, and we do not foresee a direct negative societal impact. It could benefit society where robots can be used to help.

\subsection{Computation}
All experiments are run on either H100 or A6000 machines, with 80GB and 49GB GPUs respectively.

\subsection{Plug-and-Play ReCycle.}
\label{sec:supple_plug_plag_recycle}
In this section, we describe how ReCycle is plugged into CP, UVA and VP baselines.

\paragraph{ReCycle on Cosmos Policy~\cite{kim2025cosmospolicy}}
Cosmos Policy (CP)~\citep{kim2025cosmospolicy} fine-tunes the Cosmos-Predict2 video
diffusion transformer into a unified policy, world model, and value function through
latent frame injection. Actions, proprioception, and values are encoded as additional
latent frames and packed with the image latents into one sequence
$z=[s,a,s',V]$ (Eq.~\ref{eq:packed}). A conditioning mask selects which frames are
given and which are denoised: the policy mask $m_{\mathrm{pol}}$ generates $a$ from
$s$, and the world-model mask $m_{\mathrm{fd}}$ generates $s'$ from $(s,a)$. The
forward path therefore already exists. We add the inverse path with a single new
mask, $m_{\mathrm{id}}$, which conditions on the current and next image latents and
denoises the action frame. This requires no new parameters, because all three roles
share the same denoiser $f_\theta$. For an action-free clip, we encode the frame pair
$(o_t,o_{t+1})$ with the Cosmos VAE and apply slot-wise mixup to the image frames
only. We then run the two-pass cycle. The inverse pass under $m_{\mathrm{id}}$
yields the action estimate $\hat a_t$, which is injected into the action frame of a
forward pass under $m_{\mathrm{fd}}$. The predicted next-frame latent is scored
against $\tilde o_{t+1}$ with the reconstruction loss $\mathcal{L}_{\text{cycle}}$.
Gradients flow through both passes, so the inverse role learns to emit actions the
world model can use, and the world model learns to use them. We retain CP's training
recipe: the EDM denoising objective, its hybrid log-normal--uniform noise schedule,
and modality normalization to $[-1,1]$. Training runs for $45$k iterations, of which
$T_{\mathrm{warm}}=40$k use $\mathcal{L}_{\text{policy}}$ only. For the final $5$k
iterations, $\mathcal{L}_{\text{var}}$ and $\mathcal{L}_{\text{cycle}}$ are also
enabled ($\lambda_{\text{var}}=0.5$, $\lambda_{\text{cycle}}=1$, $\alpha=0.2$), with
$N_L$ labeled samples and $N_U$ unlabeled clips per GPU per step.
Inference is unchanged: the policy is sampled under $m_{\mathrm{pol}}$ with 5
denoising steps, and $m_{\mathrm{id}}$ is used only during training.

\paragraph{ReCycle on UVA~\cite{li2025uva}}
The Unified Video Action model (UVA)~\cite{li2025uva} is a masked autoregressive transformer (MAR-B, 262M parameters) that operates on VAE tokens of four past and four future frames and is trained with two diffusion heads: one that denoises the masked future-frame tokens and one that denoises a chunk of $K{=}16$ actions. A single network serves as policy, forward model, or inverse model depending on which inputs are masked: in \emph{inverse} mode the future frames are visible and the actions are predicted, and in \emph{dynamics} mode the past frames and the actions are visible and the future tokens are predicted. Because both directions already exist, the ReCycle loss is a direct composition of the two modes. Given an action-free clip $v$ with past frames $v_{\mathrm{p}}$ and future frames $v_{\mathrm{f}}$ (VAE tokens $z_{\mathrm{p}}, z_{\mathrm{f}}$), we run the inverse mode on $z_{\mathrm{f}}$ and draw an action chunk from the action head with a short, differentiable $S{=}8$-step ancestral sampler, $\hat{a} = \mathrm{IDM}_\theta(z_{\mathrm{f}})$, keeping the sampling steps in the computation graph. We then run the dynamics mode with $z_{\mathrm{p}}$, a random token mask $m$, and $\hat{a}$ injected through the model's action-projection layer, and apply UVA's own masked video diffusion loss to the future tokens:
\begin{equation}
\mathcal{L}_{\mathrm{cycle}}^{\mathrm{UVA}}
= \mathbb{E}_{t,\epsilon,m}\Big[\, m \odot \big\| \epsilon - \epsilon_\theta\big(z_{\mathrm{f},t};\, z_{\mathrm{p}},\, \mathrm{IDM}_\theta(z_{\mathrm{f}}),\, t\big) \big\|_2^2 \Big],
\qquad
\mathcal{L} = \mathcal{L}_{\mathrm{UVA}} + \lambda_{\mathrm{cycle}}\,\mathcal{L}_{\mathrm{cycle}}^{\mathrm{UVA}},
\end{equation}
where $\mathcal{L}_{\mathrm{UVA}}$ is the original objective on labeled demonstrations (a task mode sampled uniformly per batch) and $\lambda_{\mathrm{cycle}}{=}1$. Gradients flow through both passes, so the inverse head is trained to emit actions that let the dynamics head reconstruct the observed future, and the dynamics head is trained to use them. The empty-string CLIP embedding replaces the instruction for unlabeled clips. Each optimizer step uses 32 labeled samples and 4 SSv2 clips per GPU (8 frames, temporal stride 2, resized to $256^2$). Inference is unchanged: the policy mode never reads the action input.

\paragraph{ReCycle on Video Policy~\cite{liang2025video}}
Video Policy~\cite{liang2025video} fine-tunes a Stable Video Diffusion U-Net to predict a 25-frame video (one conditioning frame followed by eight frames from each of three cameras) and decodes a chunk of $K{=}32$ actions from the U-Net's intermediate features with a separate pose branch: a 3D-convolutional vision encoder followed by a 1D diffusion U-Net over the action sequence, trained jointly in the EDM framework with the video and action noise levels harmonized. The inverse direction is therefore built in (features of a noised clip $\rightarrow$ actions), but the video model is not conditioned on actions, so there is no forward direction to close the cycle. We add one with a zero-initialized MLP $g_\phi$ that maps the action chunk into the U-Net's time-embedding space, $e \leftarrow e + g_\phi(a)$, together with a learned null token $g_\varnothing$; on labeled data the ground-truth chunk is supplied with 50\% dropout to the null token, and at inference the null token is always used, so the ReCycle model samples exactly like the baseline. For an unlabeled clip with first-stage latents $x$, the cycle uses two denoiser passes. First, an inverse pass at noise level $\sigma_1 \sim p(\sigma)$ with the pose input set to pure noise yields the one-shot denoised action estimate $\hat{a} = \mathrm{clip}\big(D^{\mathrm{pose}}_\theta(x + \sigma_1\epsilon,\ \sigma_1\epsilon;\ \sigma_1),\,-1,1\big)$. Second, a forward pass at an independent level $\sigma_2$ conditions the video branch on $\hat{a}$ and is scored with the standard EDM-weighted denoising loss:
\begin{equation}
\mathcal{L}_{\mathrm{cycle}}^{\mathrm{VP}}
= \mathbb{E}_{\sigma_1,\sigma_2,\epsilon,\epsilon'}\Big[\, w(\sigma_2)\, \big\| D^{\mathrm{video}}_\theta\big(x + \sigma_2\epsilon';\ \sigma_2,\ g_\phi(\hat{a})\big) - x \big\|_2^2 \Big],
\qquad
\mathcal{L} = \mathcal{L}_{\mathrm{VP}} + \lambda_{\mathrm{cycle}}\,\mathcal{L}_{\mathrm{cycle}}^{\mathrm{VP}},
\end{equation}
with $\lambda_{\mathrm{cycle}}{=}1$ and $w(\sigma)$ the EDM weighting with $\sigma_{\mathrm{data}}{=}1$. The gradient of $\mathcal{L}_{\mathrm{cycle}}^{\mathrm{VP}}$ reaches the action-conditioning MLP, then through $\hat{a}$ into the pose U-Net, the vision encoder, and the U-Net features of the inverse pass, so both directions are trained. Each unlabeled clip is placed in all three camera streams with its first frame as the conditioning frame and the empty instruction; one clip accompanies four labeled samples per GPU per step. Following the protocol of the main experiments, the cycle term is enabled only after the baseline has converged (10k fine-tuning steps), and the ReCycle model is trained for a further 5k steps from that checkpoint.

\subsection{Additional Results}
\begin{table}[t]
\centering
\caption{\textbf{Full-suite results with higher-precision evaluation.}
Each backbone is compared with itself, with and without ReCycle, under identical labeled data, training budget, and evaluation episodes.
All entries: 50 episodes per task, mean $\pm$ std over 3 seeds.
ReCycle uses 2k unlabeled clips.}
\label{tab:main_fullsuite}
\setlength{\tabcolsep}{6pt}
\begin{tabular}{llccc}
\toprule
Backbone & Benchmark & Episodes / seed & Baseline & + ReCycle \\
\midrule
Cosmos Policy & RoboCasa (24 tasks) & 1{,}200 & 67.3 $\pm$ 0.3 & \textbf{69.1 $\pm$ 0.5} \\
Cosmos Policy & LIBERO-10 (10 tasks) & 500 & 94.3 $\pm$ 0.5 & \textbf{98.0 $\pm$ 0.3} \\
\midrule
UVA & LIBERO-10 (10 tasks) & 500 & 85.0 $\pm$ 0.4 & \textbf{88.5 $\pm$ 0.5} \\
Video Policy & RoboCasa (24 tasks) & 1{,}200 & 43.0 $\pm$ 0.6 & \textbf{47.9 $\pm$ 0.8} \\
\bottomrule
\end{tabular}
\end{table}
\begin{table}[t]
\centering
\caption{\textbf{Does the gain come from the unlabeled video?}
Cosmos Policy on RoboCasa (24 tasks $\times$ 50 trials, mean $\pm$ std over 3 seeds).
All variants use the same labeled data and a 45k-iteration budget (40k warm start + 5k).
Row~2 adds the inverse mode with supervised training and no video; row~3 applies the cycle to the labeled demonstrations with actions removed; row~4 destroys transition structure by pairing frames from different clips.}
\label{tab:video_controls}
\setlength{\tabcolsep}{5pt}
\resizebox{\linewidth}{!}{%
\begin{tabular}{clllc}
\toprule
\# & Variant & Inverse mode trained by & Unlabeled data & RoboCasa-24 (\%) \\
\midrule
1 & CP (policy + forward) & --- & --- & 67.3 $\pm$ 0.7 \\
2 & CP, three modes supervised & supervised on $\mathcal{D}_L$ & --- & 67.8 $\pm$ 0.7 \\
3 & Cycle on action-stripped demos & cycle & $\mathcal{D}_L$ w/o actions & 68.6 $\pm$ 0.4 \\
4 & Cycle on shuffled pairs & cycle & SSv2-2k, $(o_t, o'_{t+k})$ across clips & 67.8 $\pm$ 0.1 \\
\midrule
5 & \textbf{ReCycle (ours)} & cycle & SSv2-2k & \textbf{69.1 $\pm$ 0.5} \\
\bottomrule
\end{tabular}}
\end{table}
\begin{table}[t]
\centering
\caption{\textbf{Is the latent action a shortcut code for the next frame?}
Latent MSE on held-out pairs. A frame code would allow $o_{t+1}$ to be decoded from $\hat{a}_t$ alone, and would transfer the donor clip's frame when swapped. A genuine action does neither, but is necessary for predicting $o_{t+1}$ from $o_t$.}
\label{tab:shortcut}
\setlength{\tabcolsep}{6pt}
\begin{tabular}{lc}
\toprule
Setting & Latent MSE $\downarrow$ \\
\midrule
\multicolumn{2}{l}{\emph{(a) Decoding $o_{t+1}$}} \\
\quad Copy $o_t$ (trivial baseline) & 0.0010 \\
\quad MLP decoder from $\hat{a}_t$ only & 0.0030 \\
\quad Forward model from $(o_t, \hat{a}_t)$ & \textbf{0.0005} \\
\midrule
\multicolumn{2}{l}{\emph{(b) Action swap: $\hat{a}_t$ replaced by one from another clip}} \\
\quad Error vs.\ own $o_{t+1}$, original $\hat{a}_t$ & 0.0005 \\
\quad Error vs.\ own $o_{t+1}$, swapped $\hat{a}_t$ & 0.0034 \ ($7\times$) \\
\quad Error vs.\ donor's $o_{t+1}$, swapped $\hat{a}_t$ & 0.13 \\
\bottomrule
\end{tabular}
\end{table}
\paragraph{Latent-action diagnostics.}
Because the inverse and forward passes share one network and the action slot is a full-size latent frame, the cycle could in principle be minimized by writing an encoding of $o_{t+1}$ into $\hat{a}_t$.
Tab.~\ref{tab:shortcut} rules this out.
A decoder given $\hat{a}_t$ alone is \emph{worse than copying $o_t$} (0.0030 vs.\ 0.0010), so $\hat{a}_t$ does not contain the next frame.
Swapping $\hat{a}_t$ across clips raises the forward error $7\times$, so the forward model relies on the action and does not ignore it.
The swapped prediction also does not move toward the donor's frame.
$\hat{a}_t$ is thus insufficient on its own but necessary given $o_t$, which is the behavior of an action rather than of a frame code.
\begin{table}[t]
\centering
\caption{\textbf{Gradient conflict between imitation and cycle objectives.}
Cosine similarity between $\nabla_\theta \mathcal{L}_{policy}$ and $\nabla_\theta \mathcal{L}_{cycle}$ on the shared DiT parameters, averaged over 100 batches during the first 1k cycle iterations (RoboCasa). Success rates as in Tab.~\ref{tab:curriculum_warmup} (10 episodes per task).}
\label{tab:grad_cos}
\setlength{\tabcolsep}{8pt}
\begin{tabular}{lcc}
\toprule
Cycle enabled at & $\cos(\nabla\mathcal{L}_{policy}, \nabla\mathcal{L}_{cycle})$ & Success (\%) \\
\midrule
Iter.\ 0 (no warm start) & $-0.34$ & 33.21 \\
Iter.\ 20k & $\phantom{-}0.28$ & 60.12 \\
Iter.\ 40k (ours) & $\phantom{-}\mathbf{0.52}$ & \textbf{79.17} \\
\bottomrule
\end{tabular}
\end{table}
\paragraph{Gradient conflict.}
Without a warm start, the imitation and cycle gradients are negatively aligned ($\cos = -0.34$), so the cycle objective actively opposes the supervised signal on the shared parameters.
After a 40k-iteration warm start, the two gradients become positively aligned ($\cos = 0.52$).
This directly supports the curriculum design in Sec.~\ref{sec:method_gap}.
\paragraph{Variance reweighting.}
$\mathcal{L}_{var}$ is a minor, optional stabilizer: it contributes $+0.67$\,pp in Tab.~\ref{tab:loss_ablation}, while the warm start and mixup account for most of the gain.
The effective per-sample weight on the labeled action loss is $w_i = 1 + \lambda_{var} A_i$.
Because $A_i$ is standardized within the batch, the mean weight is exactly 1, so the term redistributes emphasis among samples without changing the overall loss scale.
The weight $w_i$ becomes negative only when $A_i < -1/\lambda_{var}$.
With $\lambda_{var} = 0.05$, this would require an error more than 20 batch standard deviations above the mean, which does not occur in practice.
\begin{table*}[t]
\centering
\caption{\textbf{Training and inference configuration for each backbone.}}
\label{tab:config}
\small
\setlength{\tabcolsep}{4pt}
\renewcommand{\arraystretch}{1.15}
\scalebox{0.8}{
\begin{tabular}{p{2.9cm}p{4.6cm}p{3.6cm}p{4.2cm}}
\toprule
& Cosmos Policy & UVA & Video Policy \\
\midrule
Backbone & Cosmos-Predict2 DiT, 2B (28 blocks, width 2048, Wan2.1 VAE) & MAR-B (262M), KL-16 VAE & SVD video U-Net (width 320) + vision encoder and pose decoder \\
Added parameters & 0 (new mask $m_{id}$) & 0 & Action MLP (224$\to$1280$\to$1280) + null token: 1.93M \\
Optimizer & FusedAdam, $\beta{=}(0.9, 0.99)$, wd 0.1, $\epsilon{=}10^{-8}$, grad-clip 1.0 & AdamW, $\beta{=}(0.9, 0.95)$, wd 0.02 & Adam \\
LR / schedule & $10^{-4}$; 1k linear warm-up, linear decay to $0.3\times$ over 30k, then constant $0.06\times$ & $10^{-4}$; cosine, 500 warm-up steps & $10^{-5}$ (vision encoder, pose decoder $5\times$); constant \\
Total iters / $T_{warm}$ & 45k / 40k & 15k / 10k & 15k / 10k \\
Batch ($N_L$ + $N_U$ per GPU) & 25 + 1, grad.\ accum.\ 2 (global labeled 200) & 32 + 4 (8-frame clips) & 1 + 1 (25-frame clips) \\
GPUs & 4$\times$H100 & 6$\times$H100 (warm start), 5$\times$H100 (cycle) & 5$\times$H100 \\
Precision & bf16 & fp32 + EMA & fp16 mixed \\
Unlabeled data & 2k PhyCo clips
& 2k SSv2 clips & 2k SSv2 clips \\
Losses after warm start & $\mathcal{L}_{policy}, \mathcal{L}_{var}, \mathcal{L}_{cycle}$ & $\mathcal{L}_{policy}, \mathcal{L}^{UVA}_{cycle}$ & $\mathcal{L}_{policy}, \mathcal{L}_{cycle}$ \\
$\lambda_{cycle}$ / $\lambda_{var}$ & 1.0 / 0.05 & 1.0 / --- & 1.0 / --- \\
Mixup $\alpha$ & 0.2 & 0.2 & 0.2 \\
Inverse-pass sampling & Single-step $x_0$ estimate, $\sigma$ from training distribution & 8-step differentiable ancestral & Single-step $x_0$ of pose branch (pose input pure noise), $\sigma$ from training distribution \\
Inference & 5 denoising steps (action), 1 (future state, value); $m_{pol}$ only & 100 action-diffusion steps, 1 MAR iter., temp.\ 0.95 & Euler EDM, 30 steps, linear guidance 1.0$\to$2.5 \\
Noise schedule & Hybrid EDM: log-normal ($P_{mean}{=}\ln 4$, $P_{std}{=}1.2$) + uniform high-$\sigma$ part, $\sigma \in [0.01, 200]$ & DDPM cosine, 1000 steps & EDM log-normal ($P_{mean}{=}1.0$, $P_{std}{=}1.6$), $\sigma_{max}{=}700$ \\
\bottomrule
\end{tabular}}
\end{table*}